\ifdefined\pdfminorversion\pdfminorversion=7\relax\fi
\documentclass[pdflatex,sn-nature]{cq-jnl}%

\usepackage{graphicx}%
\usepackage{multirow}%
\usepackage{amsmath,amssymb,amsfonts}%
\usepackage{amsthm}%
\usepackage{mathrsfs}%
\usepackage[title]{appendix}%
\usepackage{xcolor}%
\usepackage{textcomp}%
\usepackage{booktabs}%
\usepackage{tikz}


\theoremstyle{thmstyleone}%

\theoremstyle{thmstyletwo}%

\theoremstyle{thmstylethree}%

\usepackage{array,longtable}
\begin{document}

\title[CardioQuery]{CardioQuery: A query-driven cardiovascular foundation model unifying waveform prediction and representation transfer}

\author*[1]{\fnm{Bo} \sur{Cui}}\email{m.r.cui@utwente.nl}

\author[1]{\fnm{Yaowen} \sur{Zhang}}\email{y.zhang-12@utwente.nl}

\author[1]{\fnm{Monique} \sur{Tabak}}\email{m.tabak@utwente.nl}
\author*[1]{\fnm{Ying} \sur{Wang}}\email{imwywk@gmail.com}

\affil*[1]{\orgdiv{Department of Biomedical Signals and Systems}, \orgname{University of Twente}, \orgaddress{\street{Drienerlolaan 5}, \city{Enschede}, \postcode{7522 NB}, \country{Netherland}}}

\maketitle

\section{Introduction}\label{sec1}
Cardiovascular diseases remain a leading cause of death worldwide, underscoring the importance of monitoring cardiac electrical activity and circulatory dynamics.~\cite{WHOLeadingCausesOfDeath} Electrocardiography (ECG) records the electrical activity of the heart, photoplethysmography (PPG) tracks pulse-related changes in peripheral blood volume, and the arterial blood pressure (ABP) waveform captures how arterial pressure varies over each cardiac cycle. For diagnostic assessment, clinicians rely on ECG recordings with sufficient lead coverage and waveform fidelity to identify abnormalities in cardiac rhythm and morphology.~\cite{Kligfield2007ECG} In intensive care, continuous ECG and PPG, together with invasive ABP monitoring when clinically indicated, provide complementary information about cardiac rhythm and haemodynamics.~\cite{Jorge2022ICUMonitoring} Outside the clinic, wrist-worn PPG and on-demand single-lead ECG allow patients to monitor their heart rhythm during daily activities and can help capture intermittent arrhythmias.~\cite{vanVliet2025AmbulatoryAF} In practice, the available sensors determine which signals and leads can be recorded, while motion and inconsistent sensor contact during daily activities can distort waveform features or leave gaps in the recording.~\cite{Jamieson2025Wearables,Zhao2023Cuffless}

Waveform reconstruction can compensate for incomplete cardiovascular measurements by imputing missing segments in recorded signals~\cite{Banerjee2021ECGImputation,PulseImpute}, recovering unrecorded ECG leads from the available leads~\cite{Golany2021Koopman,Mason2024LeadReconstruction}, or predicting a waveform from a different modality~\cite{Zhu2019ECGReconstruction,CardioGAN,PPG2ABP}. Task-specific models typically learn a fixed mapping between the available signals and the waveform to be recovered. For example, CardioGAN synthesises ECG from PPG, whereas PPG2ABP predicts continuous ABP from PPG~\cite{CardioGAN,PPG2ABP}. Even with the same input sensor, these two applications require separately trained models. Cardiovascular foundation models use pretraining to learn waveform representations that can be reused across tasks within ECG~\cite{STMEM,ECGFM,ECGFounder} or PPG~\cite{PaPaGei}. Multimodal pretraining extends this principle to different types of measurements recorded together. For example, CardioFM jointly encodes paired lead~II ECG and PPG, allowing features of cardiac electrical activity and peripheral pulsation to inform one another~\cite{CardioFM}. For waveform reconstruction, the cardiac sensing foundation model (CSFM) learns representations from heterogeneous cardiovascular signals and text, then maps those representations to a target waveform through a downstream dense regression head for cross-lead and cross-modal prediction~\cite{Gu2026CSFM}. UniCardio takes a generative approach. Its diffusion transformer uses task-dependent attention masks and modality-specific decoders to denoise, impute or synthesise waveforms from different combinations of observed signals~\cite{Chen2026UniCardio}. A remaining challenge is to recover the requested waveform directly with the same pretrained weights as both the available signals and the target change, whether the target is a missing interval within a lead, an entire unrecorded lead or a waveform from another modality.

Multilead ECG, PPG and ABP provide complementary views of cardiac electrical activity and circulation. Which observations are most informative depends on the waveform to be recovered. Other ECG leads provide spatially distinct views of the electrical activity underlying a missing lead, whereas predicting a peripheral pulse from ECG also requires accounting for the delay between ventricular activation and pulse arrival. Existing approaches use task-specific prediction heads or modality-specific decoders to produce the requested waveform~\cite{Gu2026CSFM,Chen2026UniCardio}. A remaining challenge is to use these physiological relationships within a single pretrained model as both the observed channels and the reconstruction target change. Here we introduce CardioQuery, the first query-conditioned cardiovascular foundation model to unify within- and cross-modal waveform reconstruction across diverse signal combinations. During pretraining, a shared Transformer encoder captures waveform morphology at multiple temporal scales, and each target query specifies the task, modality, channel and temporal position of the waveform to be recovered. A learned cross-modal lag bias guides the decoder towards observations at time offsets specific to each ordered pair of modalities. At inference, changing the observed channels and target queries allows the same pretrained encoder--decoder to perform all seven tasks without adding a task-specific head or fine-tuning its weights.

We pre-trained CardioQuery on 17.3 million eight-second waveform windows from 39,000 patients spanning MIMIC-III-WDB, MIMIC-IV-ECG, CODE-15\%, and VitalDB~\cite{moody2020mimic3wdb,gow2023mimicivecg,ribeiro2021code15,lee2022vitaldb}, establishing a unified foundation across multilead diagnostic ECGs, intensive care, and perioperative recordings. We evaluated both direct waveform recovery from the pretrained encoder--decoder and representation transfer to downstream clinical tasks, including disease classification and vital sign estimation across diverse cohorts. Without task-specific parameter updates, the shared CardioQuery encoder--decoder achieves competitive reconstruction performance across seven tasks and further improves upon baselines after downstream task adaptation. To test how well reconstructed ECGs preserve diagnostic utility when inputs degrade, we evaluated a fixed 12-lead classifier on waveforms reconstructed from noisy two-lead recordings or from lead~II alone. With only lead~II available, the classifier retained higher diagnostic AUROC with CardioQuery reconstructions than with those from CSFM Base or U-Net. Beyond direct waveform reconstruction, representations from the shared encoder transfer effectively to downstream clinical classification and hemodynamic estimation across unseen cohorts, demonstrating how target-conditioned modeling and multi-source pretraining provide a generalizable basis for sensor-aware health monitoring.

\section{Results}\label{sec2}
\subsection{Pretraining data and the CardioQuery architecture}

We pretrained CardioQuery on data from MIMIC-III-WDB, MIMIC-IV-ECG, CODE-15, and VitalDB. The pretraining corpus combined multilead clinical ECG recordings from MIMIC-IV-ECG and CODE-15 with continuous bedside monitoring waveforms from MIMIC-III-WDB and VitalDB, encompassing diverse combinations of ECG, PPG, and ABP. Together, these datasets provided complementary channel layouts and modality configurations for learning both within- and cross-modal physiological relationships. We describe our dataset and training procedures in detail in \ref{sec:methods}. Further statistical details are available in Fig.\ref{fig:cardioquery-methods}{b} and Supplementary Table \ref{tab:s11}.

CardioQuery pairs a multiscale convolutional stem for localized waveform feature extraction with a shared Transformer encoder that integrates information across available channels and modalities, incorporating learnable cross-modal temporal biases to model physiological timing offsets (Fig.\ref{fig:cardioquery-methods}c). A shared decoder then predicts output waveforms from these encoded representations, guided by structured target queries that specify the requested channel, modality, temporal position, and task.

We pretrained CardioQuery jointly on seven waveform prediction tasks. Two involved reconstructing missing waveform segments or channels through random-patch imputation and full-channel reconstruction. The other five comprised PPG prediction from the available ECG leads, ECG lead~II prediction from PPG, and continuous ABP prediction from ECG alone, PPG alone or both. Lead~II was available in both MIMIC-III-WDB and VitalDB and provided a consistent ECG target across eligible monitoring recordings~\cite{moody2020mimic3wdb,lee2022vitaldb}. We evaluated the 51M- and 117M-parameter models directly on all seven tasks using their pretrained weights and assessed the effect of task-specific fine-tuning on the three-task cross-modal benchmark.

\subsection{CardioQuery enables query-driven direct waveform prediction across seven tasks}

\begin{figure*}[p]
    \centering
    \includegraphics[
        width=\textwidth,
        height=0.72\textheight,
        keepaspectratio
    ]{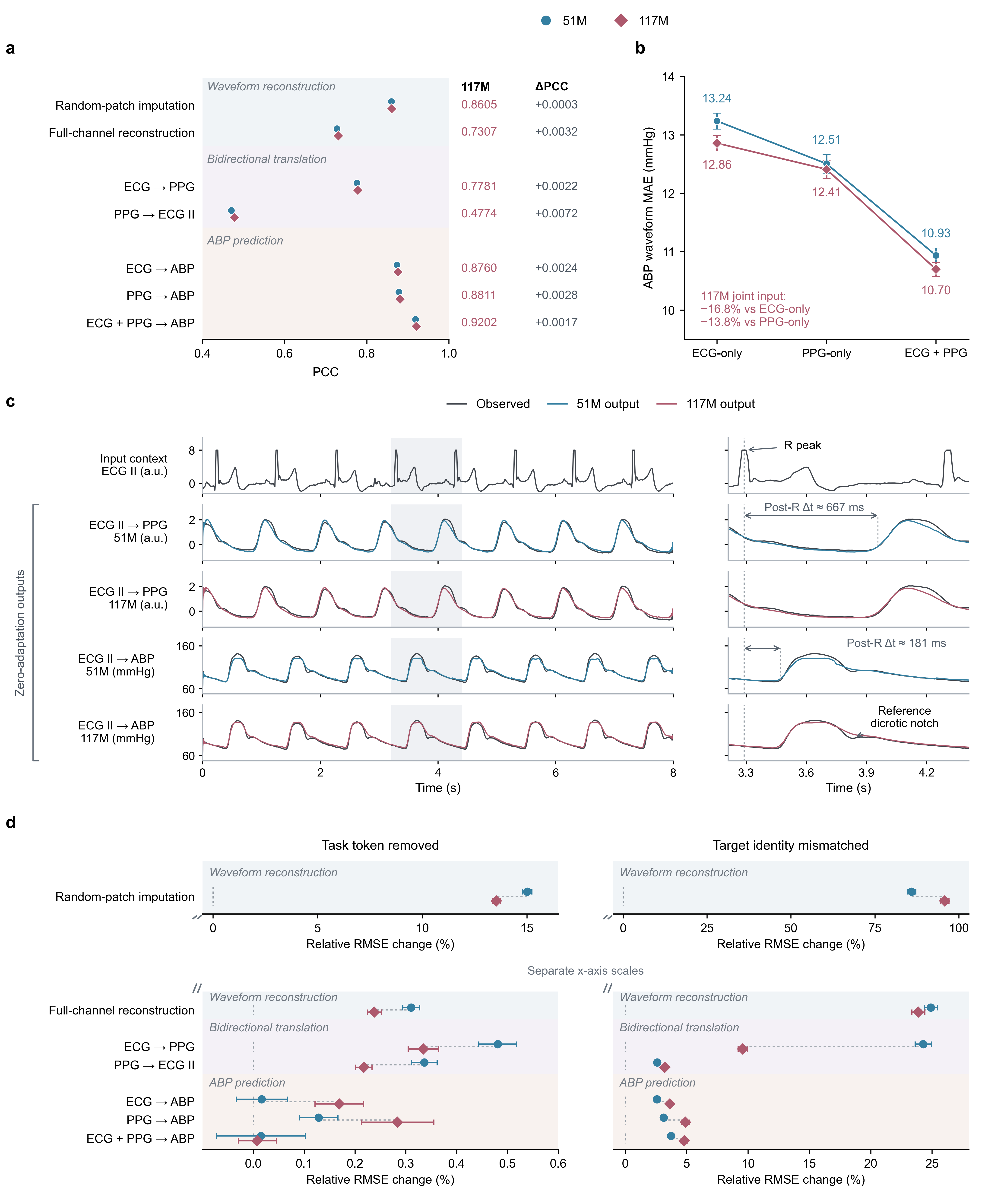}
    \caption{
        \textbf{Waveform modelling with shared pretrained weights.}
        \textbf{a}, Pearson correlation coefficient (PCC) across
        seven tasks for CardioQuery 51M and 117M.
        Background bands identify reconstruction, bidirectional
        translation and ABP prediction. Numerical columns report
        117M PCC and the difference between model scales.
        \textbf{b}, ABP waveform mean absolute error (MAE) under
        ECG-only, PPG-only and joint input. Points and error bars
        show waveform-weighted means and unadjusted 95\%
        group-robust $t$ confidence intervals.
        \textbf{c}, PPG and continuous ABP synthesis from the
        identical observed ECG lead II context without adaptation.
        Arrows identify reference R-to-pulse intervals and the
        observed dicrotic notch. ECG and PPG amplitudes are in
        normalized arbitrary units; ABP is in mmHg.
        \textbf{d}, Relative RMSE changes after removing the
        task-type token or mismatching target identity.
        Positive values indicate increased error.
        Horizontal intervals show paired 95\% confidence intervals.
        Random-patch imputation and the remaining tasks use
        separately labelled linear scales; grey connectors
        link model scales within each task.
    }
    \label{fig:cardioquery-r1}
\end{figure*}

Both the 51M and 117M CardioQuery models performed all seven waveform prediction tasks without task-specific adaptation (Fig.~\ref{fig:cardioquery-r1}a and Supplementary Table~\ref{tab:s1}). At both scales, random-patch imputation, for which portions of the target channel remained visible, achieved higher waveform correlation than reconstruction of an entirely missing channel. For the 117M model, the corresponding Pearson correlation coefficients (PCCs) were 0.8605 and 0.7307. Prediction across modalities also depended on direction. The 117M model achieved a PCC of 0.778 when predicting PPG from ECG, compared with 0.477 when predicting ECG lead~II from PPG. This asymmetry is consistent with the physiological sequence from ventricular electrical activation to peripheral pulse arrival, with PPG providing only an indirect measure of cardiac electrical activity.

Combining ECG and PPG improved ABP waveform prediction over either modality alone at both model scales (Fig.~\ref{fig:cardioquery-r1}a,b). The ECG-only condition used all ECG leads available in each eligible window. The joint-input condition used the same lead-selection rule and included PPG. For the 117M model, waveform PCC reached 0.920 with both modalities, compared with 0.876 for ECG alone and 0.881 for PPG alone. Joint-input waveform MAE was \(10.70~\mathrm{mmHg}\), a reduction of \(16.8\%\) relative to ECG alone (\(12.86~\mathrm{mmHg}\)) and \(13.8\%\) relative to PPG alone (\(12.41~\mathrm{mmHg}\)). Across all seven waveform tasks, the 117M model achieved lower RMSE and higher PCC than the 51M model (Supplementary Table~\ref{tab:s1}).

From the same eight-second segment of ECG lead~II, CardioQuery generated either a PPG or an ABP waveform by changing the target query (Fig.~\ref{fig:cardioquery-r1}c). Both outputs followed the rhythm of their respective reference waveforms. We quantified pulse timing by comparing the onset of each predicted pulse with the corresponding reference pulse foot. For the 117M model, the mean absolute timing error for matched pulse feet was \(32.4~\mathrm{ms}\) for ECG-to-PPG synthesis and \(19.0~\mathrm{ms}\) for ECG-to-ABP synthesis. In the highlighted beat, the 51M and 117M models underestimated the observed systolic peak of \(141.4~\mathrm{mmHg}\) by \(10.2~\mathrm{mmHg}\) and \(4.3~\mathrm{mmHg}\), respectively.

Structured target queries guided reconstruction across all seven tasks by specifying the requested modality and channel, and their task-type cue further improved the imputation of missing waveform segments (Fig.~\ref{fig:cardioquery-r1}d). The modality and channel together define the target identity: for ECG lead~II, the modality is ECG and the channel is lead~II. We tested the contributions of these query components by either mismatching the modality and channel identifiers together or removing the task-type cue, while holding the observed signals and evaluation targets fixed. Identity mismatch increased RMSE and reduced PCC across all seven tasks at both model scales (all 28 Holm-adjusted \(P<0.001\)). Random-patch imputation showed the largest effect. In the 117M model, identity mismatch increased imputation RMSE by \(95.8\%\) (absolute \(\Delta\mathrm{RMSE}=0.747\), 95\% CI, 0.740--0.754) and full-channel reconstruction RMSE by \(23.9\%\). For the same random-patch imputation task, removing the task-type cue increased RMSE by \(13.5\%\) at 117M (absolute \(\Delta\mathrm{RMSE}=0.105\), 95\% CI, 0.104--0.107) and by \(15.0\%\) at 51M. For each of the other six tasks, removing this cue changed RMSE by less than \(0.5\%\) at both scales (Supplementary Table~\ref{tab:s2}).

\subsection{CardioQuery improves cross-modal waveform prediction and delineates adaptation gains}
\begin{figure*}[p]
    \centering
    \includegraphics[
        width=\textwidth,
        height=0.72\textheight,
        keepaspectratio
    ]{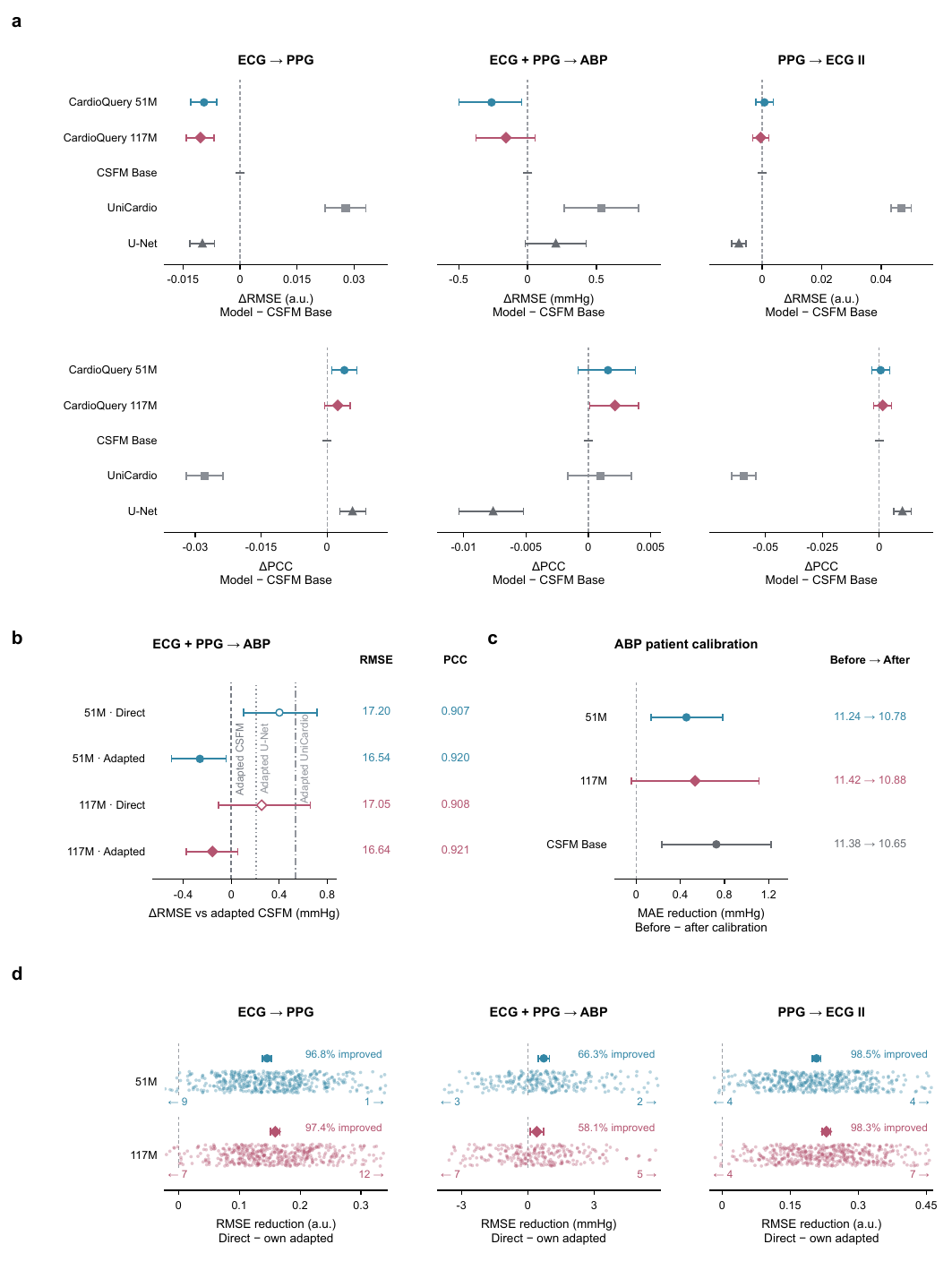}

    \caption{
        \textbf{Task adaptation and patient calibration of
        pretrained waveform models.}
        \textbf{a}, Adapted models relative to adapted CSFM Base
        for ECG-to-PPG, joint ECG--PPG-to-ABP and PPG-to-ECG II.
        Negative $\Delta\mathrm{RMSE}$ and positive
        $\Delta\mathrm{PCC}$ favour the row model.
        \textbf{b}, Direct and Adapted CardioQuery on identical
        ABP contexts. Hollow markers indicate native inference;
        filled markers indicate task adaptation.
        Vertical lines mark adapted baseline point estimates:
        CSFM at zero, U-Net at $+0.206$ and UniCardio at
        $+0.537\,\mathrm{mmHg}$.
        Horizontal intervals show paired differences from CSFM;
        numerical columns report absolute RMSE and PCC.
        \textbf{c}, Patient calibration on $516$ disjoint test
        windows from $258$ patients.
        MAE reduction is before minus after calibration;
        absolute means are also reported.
        \textbf{d}, Patient RMSE reductions, defined as Direct
        minus the mean of three own adapted-fit patient RMSEs.
        Small points represent patients; larger markers show
        equal-patient means.
        Percentages report patients with positive reductions.
        Edge arrows count observations beyond the core viewports;
        complete distributions are provided in the supplement.
    }
    \label{fig:cardioquery-r2}
\end{figure*}

Upon task adaptation, CardioQuery establishes state-of-the-art cross-modal prediction performance on the patient-disjoint benchmark, demonstrating marked statistical superiority over task-specific and foundation baselines in joint blood pressure estimation and forward pulse synthesis (Fig.~\ref{fig:cardioquery-r2}; Table~\ref{tab:r2_crossmodal}). For ABP prediction from ECG and PPG, predicted and recorded ABP waveforms were strongly correlated (PCC, 0.911--0.921), yer both CardioQuery models achieved lower RMSE point estimates than all three comparators, U-Net, CSFM-base and UniCardio (16.54--16.64~mmHg), with significantly lower patient-level paired MSE than U-Net and UniCardio. For ECG-to-PPG synthesis, both scales achieved significantly lower patient-level paired MSE than CSFM and UniCardio (all Holm-adjusted \(P=0.0090\); Supplementary Table~\ref{tab:s3}).

CardioQuery exhibits powerful zero-adaption inference capabilities that rival task-specific baselines, while retaining substantial capacity for downstream fine-tuning. Joint ABP prediction was already effective with frozen pretrained weights: CardioQuery 117M achieved an RMSE of 17.05~mmHg without task-specific adaptation, close to the 17.00~mmHg achieved by a U-Net trained specifically for this task. Adaptation further reduced CardioQuery's RMSE to 16.64~mmHg and improved patient-level paired MSE across all three tasks at both scales. For PPG-to-ECG synthesis, this improvement was also evident in waveform correlation, with PCC increasing from 0.272 to 0.442 in the 117M model. Additional patient-calibration analyses are reported in Supplementary Table~\ref{tab:s4}.
\subsection{CardioQuery leverages cross-modal temporal biases and scale-dependent structural priors}
\begin{figure*}[p]
    \centering
    \includegraphics[
        width=\textwidth,
        height=0.66\textheight,
        keepaspectratio
    ]{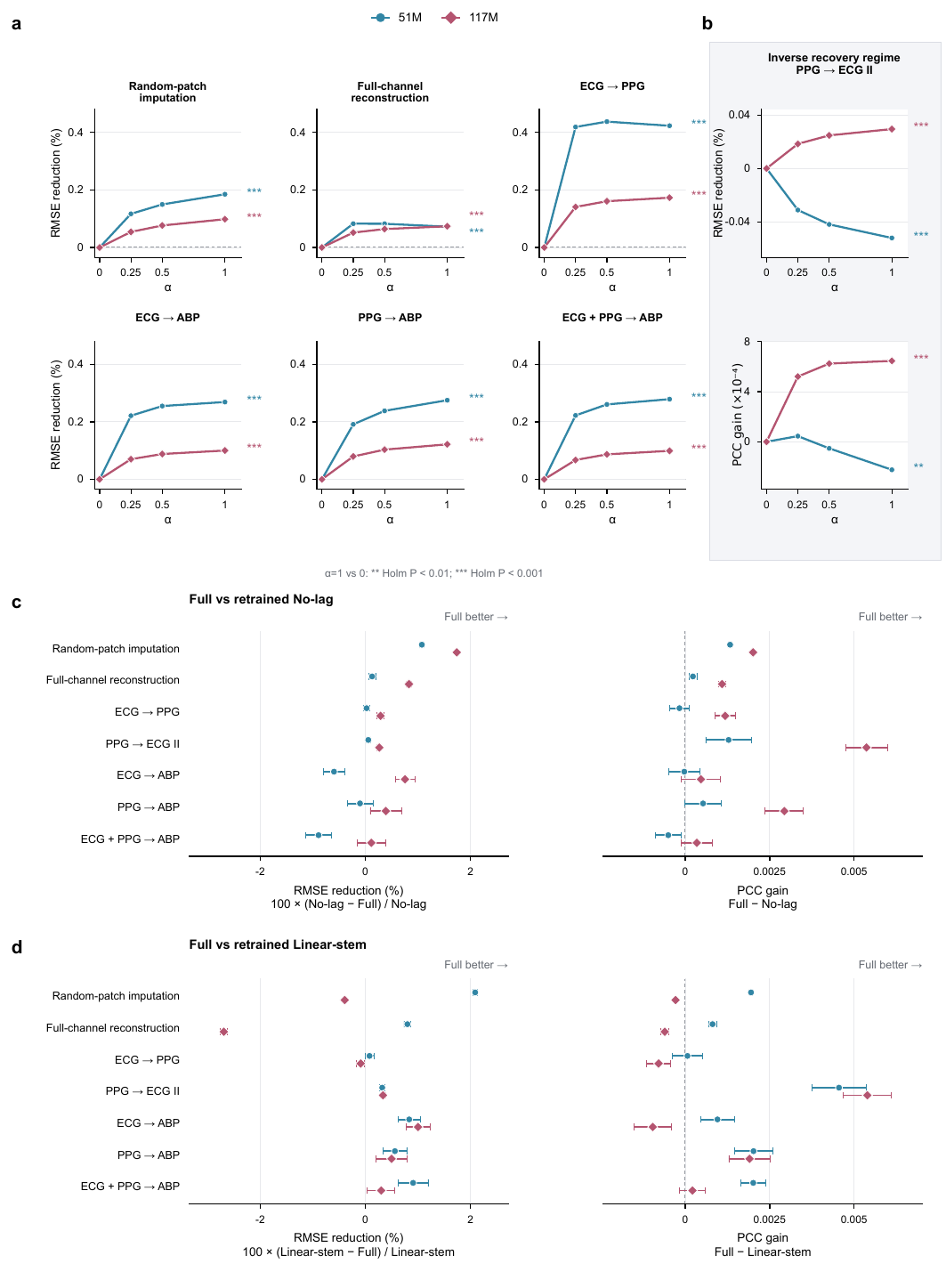}

    \caption{
\textbf{Sensitivity of waveform prediction to cross-modal lag-bias strength and retrained architectural ablations.}
\textbf{a}, Effect of varying the strength of the learned cross-modal lag bias (CLB) during inference, with pretrained weights, inputs and targets held fixed. The horizontal axis gives the multiplier applied to the bias: \(\alpha=0\) disables it and \(\alpha=1\) restores its training strength. Across six waveform tasks, RMSE reduction is expressed relative to the same model with the bias disabled, as \(100[\mathrm{RMSE}(0)-\mathrm{RMSE}(\alpha)]/\mathrm{RMSE}(0)\). For ECG-to-PPG synthesis and all three ABP tasks, both scales recovered most of the full-strength RMSE benefit at \(\alpha=0.25\), with larger relative reductions at 51M.
\textbf{b}, PPG-to-ECG lead~II synthesis showed opposite responses at the two scales. Full-strength CLB slightly increased RMSE and reduced PCC at 51M, but reduced RMSE and increased PCC at 117M. The upper panel shows relative RMSE reduction as in \textbf{a}. The lower panel shows absolute PCC gain, \(\mathrm{PCC}(\alpha)-\mathrm{PCC}(0)\), in units of \(10^{-4}\). Positive values indicate improvement in both panels. In \textbf{a,b}, asterisks mark two-sided, within-model comparisons of \(\alpha=1\) with \(\alpha=0\), with Holm adjustment across 28 comparisons (\({**}P<0.01\), \({***}P<0.001\)). Endpoint estimates and paired 95\% confidence intervals are reported in Supplementary Table~\ref{tab:s5}.
\textbf{c,d}, Comparison of the full model with a counterpart retrained without the CLB (\emph{No-lag}, \textbf{c}) or with a linear input projection in place of the multiscale convolutional stem (\emph{Linear-stem}, \textbf{d}). Points show relative RMSE reduction (left) and absolute PCC gain (right) for the full model relative to its retrained counterpart. Positive values favour the full model. Horizontal bars indicate unadjusted paired 95\% confidence intervals.
}
    \label{fig:cardioquery-r3}
\end{figure*}

The cross-modal lag bias (CLB) guides decoder attention towards observations at time offsets learned during pretraining. Each attention head learns a preferred offset and its width for each ordered pair of input and target modalities. These parameters are shared across recordings. With the pretrained weights, inputs and targets held fixed, we varied the strength of the bias at inference (Fig.~\ref{fig:cardioquery-r3}a,b). For ECG-to-PPG synthesis and all three ABP prediction tasks, one-quarter strength recovered 65--99\% of the RMSE reduction obtained with the full bias relative to disabling it. Across both model scales, the full bias improved 26 of 28 task--metric comparisons. The two exceptions were in PPG-to-ECG synthesis at 51M, where the full bias slightly worsened both RMSE and PCC. At 117M, it improved both metrics for the same task (Supplementary Table~\ref{tab:s5}).

Retraining ablations reveal that the cross-modal temporal bias acts as an essential inductive constraint during pretraining. The full 117M model achieved lower aggregate RMSE and higher aggregate PCC on all seven tasks than retrained without the temporal bias (\emph{No-lag}; Fig.~\ref{fig:cardioquery-r3}c). For random-patch reconstruction, aggregate RMSE was 0.7789 with CLB and 0.7947 without it. At 51M, the benefits were concentrated in random-patch and full-channel reconstruction, with a further gain in group-averaged PCC for PPG-to-ECG synthesis (Supplementary Table~\ref{tab:s6}).

Evaluating the multiscale convolutional stem confirms its critical role in extracting multi-resolution waveform morphology, delivering broad reconstruction gains at smaller capacity and specialized enhancements as model scale increases. The multiscale convolutional stem improved PPG-to-ECG synthesis at both model scales and benefited a broader range of tasks at 51M (Fig.~\ref{fig:cardioquery-r3}d). Compared with a model retrained with a linear input projection, the full 51M model also performed better on random-patch imputation, full-channel reconstruction and all three ABP tasks. At 117M, the stem improved selected ABP metrics as well as inverse ECG synthesis, whereas the linear projection performed better on the two reconstruction tasks under group-balanced evaluation (Supplementary Table~\ref{tab:s6}).

\subsection{CardioQuery transfers shared representations across clinical cohorts and preserves the diagnostic utility of predicted waveforms}

\begin{figure*}[p]
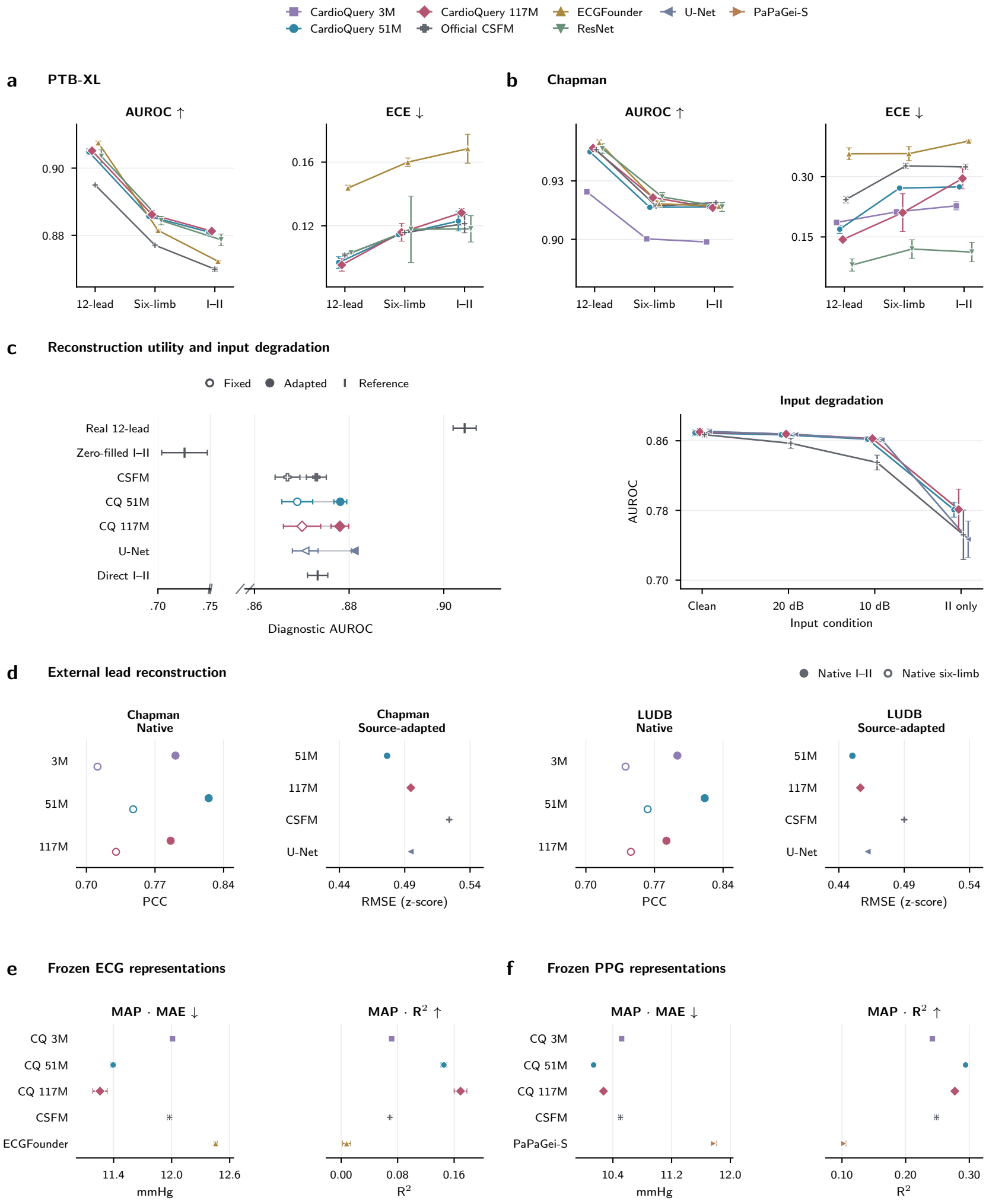

    \centering
    \resizebox{!}{0.70\textheight}{%
%
    }
    \caption{
        \textbf{External diagnostic transfer, lead reconstruction and hemodynamic representation probing.}
        \textbf{a,b}, Diagnostic AUROC and expected calibration error on PTB-XL and Chapman across three lead configurations.
        \textbf{c}, PTB-XL diagnostic AUROC after lead completion. Left, fixed (open) and separately trained (filled) classifiers with three reference conditions (ticks). Right, fixed-classifier performance with clean, noisy and lead-II-only inputs.
        \textbf{d}, External reconstruction on Chapman and LUDB. Native PCC uses leads I and II (filled) or the six limb leads (open). Source-adapted RMSE is in $z$-score units after training on PTB-XL with leads I and II.
        \textbf{e,f}, VitalDB mean arterial pressure estimation from frozen ECG or PPG features. Points and bars in \textbf{a--c,e,f} show means and sample SD across three fits. Panel \textbf{d} shows single-checkpoint estimates.
        AUPRC and pressure endpoints are reported in Extended Data Table~\ref{tab:r4_diagnosis} and Supplementary Tables~\ref{tab:s7} and~\ref{tab:s10}. Supplementary Fig.~\ref{fig:s4-task-adaptation} shows task adaptation.
        }
    \label{fig:cardioquery-r4}
\end{figure*}

CardioQuery retained discrimination for multilabel ECG diagnosis as lead coverage decreased on PTB-XL and had lower 12-lead calibration error than the cardiovascular foundation model CSFM Base and the ECG-specific foundation model ECGFounder on both diagnostic cohorts. On the PTB-XL ECG dataset, linear probes fitted to frozen CardioQuery 117M representations achieved higher macro AUROC than Official CSFM Base and a ResNet trained from scratch across all three lead configurations for classification of five diagnostic superclasses (Fig.~\ref{fig:cardioquery-r4}a,b and Extended Data Table~\ref{tab:r4_diagnosis}). With all 12 leads, CardioQuery achieved the highest AUPRC (0.7727) and the lowest expected calibration error (ECE, 0.0953) in the original benchmark comparison. ECE measures how closely predicted diagnostic probabilities agree with observed label frequencies across probability bins. ECGFounder achieved a slightly higher 12-lead AUROC than CardioQuery (0.9094 versus 0.9065). With six limb leads, CardioQuery had a higher AUROC than ECGFounder (0.8827 versus 0.8768), and this advantage widened when only leads~I and~II were available (0.8766 versus 0.8654). In the two-lead setting, CardioQuery also achieved a higher AUPRC than ECGFounder (0.7151 versus 0.6900). On a second ECG dataset, Chapman--Shaoxing--Ningbo, CardioQuery achieved a 12-lead AUROC close to that of CSFM Base for classification across 45 diagnostic labels (0.9468 versus 0.9460), with lower ECE (0.1435) than either CSFM Base (0.2430) or ECGFounder (0.3571) (Supplementary Table~\ref{tab:s7}).

Reconstructing missing leads with CardioQuery improved diagnostic discrimination over zero-filling and preserved more of that discrimination than CSFM Base or a task-specific U-Net when only lead~II remained. After the reconstructor was adapted on the PTB-XL training folds, a fixed ResNet classifier trained on real 12-lead ECGs achieved an AUROC of 0.8701 on 12-lead ECGs reconstructed from leads~I and~II, compared with 0.7255 when the missing leads were zero-filled (Fig.~\ref{fig:cardioquery-r4}c). In a separate experiment, we adapted the classifier to the reconstructed ECGs by training a new ResNet from scratch on reconstructed training ECGs. This yielded an AUROC of 0.8780 for CardioQuery reconstructions, compared with 0.8731 for CSFM Base reconstructions under the same protocol and 0.8733 for a ResNet trained directly on the two recorded leads. To test whether the reconstructed ECGs remained diagnostically useful when the input recordings were noisy or one of the two leads was lost, we repeated the fixed-classifier evaluation under each condition. With Gaussian noise added to the inputs at a signal-to-noise ratio of 10~dB, CardioQuery retained an AUROC of 0.8625. When only lead~II remained, AUROC was 0.7811 for CardioQuery, 0.7521 for CSFM Base and 0.7469 for U-Net (Supplementary Table~\ref{tab:s8}).

We next tested whether lead reconstruction transferred beyond PTB-XL by comparing the predicted leads with their recorded counterparts on two external cohorts. Using its pretrained weights and only leads~I and~II as inputs, CardioQuery achieved waveform correlations of 0.7860 on Chapman--Shaoxing--Ningbo and 0.7822 on the Lobachevsky University Electrocardiography Database (LUDB) (Fig.~\ref{fig:cardioquery-r4}d). After adaptation on PTB-XL, reconstruction RMSE was 0.4947 on Chapman and 0.4564 on LUDB, compared with 0.5241 and 0.4900 for CSFM Base. On Chapman, CardioQuery's RMSE was close to that of U-Net (0.4944). On LUDB, it was lower than U-Net's (0.4618). Both evaluations used the external cohorts exclusively for reconstruction testing (Supplementary Table~\ref{tab:s9}).

Frozen CardioQuery representations also supported direct prediction of three blood pressure values per recording window from either ECG or PPG alone, with lower errors across all three endpoints than CSFM Base and the corresponding single-modality specialist. On the VitalDB test cohort, linear predictors fitted to ECG features achieved mean absolute errors of 15.42, 9.27 and \(11.26~\mathrm{mmHg}\) for systolic, diastolic and mean arterial pressure, respectively, each lower than the corresponding error for CSFM Base or ECGFounder (Fig.~\ref{fig:cardioquery-r4}e,f). With PPG alone, CardioQuery also yielded lower errors than CSFM Base and the PPG-specific foundation model PaPaGei-S for all three endpoints. For mean arterial pressure, the error was \(10.27~\mathrm{mmHg}\) for CardioQuery, \(10.50~\mathrm{mmHg}\) for CSFM Base and \(11.77~\mathrm{mmHg}\) for PaPaGei-S (Supplementary Table~\ref{tab:s10}).

\subsection{Choosing a CardioQuery model for waveform prediction under signal and computational constraints}

\begin{figure*}[p]
    \centering
    \includegraphics[width=\textwidth,height=0.62\textheight,keepaspectratio]{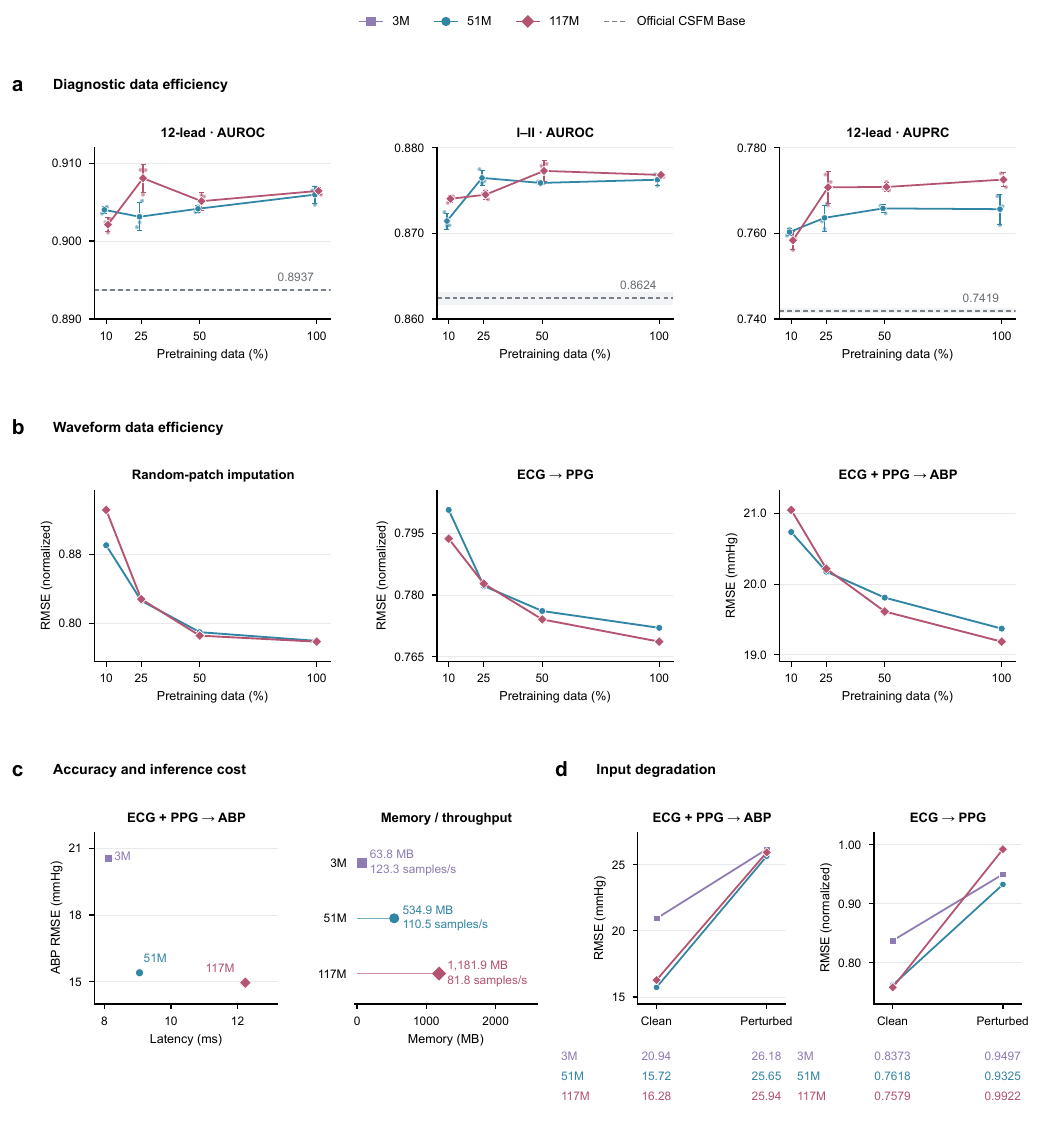}
    \caption{\textbf{Pretraining data, model capacity and input quality shape predictive performance.}
    \textbf{a}, Frozen linear-probe performance on PTB-XL using 10\%, 25\%, 50\% or 100\% of the CardioQuery pretraining corpus. Panels show 12-lead AUROC, I--II AUROC and 12-lead AUPRC. Points and error bars indicate means and sample SD; faint points show individual fits. Gray dashed lines and shaded bands show the Official CSFM Base mean and sample SD on the same test cohort.
    \textbf{b}, Direct waveform prediction across pretraining-data fractions for random-patch imputation, ECG-to-PPG synthesis and joint ECG--PPG-to-ABP prediction. RMSE is expressed in normalized amplitude units for the first two tasks and in mmHg for ABP.
    \textbf{c}, Left, joint ABP RMSE versus single-sample latency on a common capped validation subset. Right, peak GPU memory (lollipops) and throughput (numeric labels). Inference used one NVIDIA H100, bfloat16 and batch size one.
    \textbf{d}, Matched-clean and equal-condition perturbation-averaged RMSE for joint ABP prediction and ECG-to-PPG synthesis. Model-coloured rows below the endpoints report the corresponding RMSE values.
    Supplementary Table~\ref{tab:s11} gives the data-fraction results for all seven tasks. Supplementary Figs.~\ref{fig:s-r6-paired} and~\ref{fig:s-r6-perturbations} show paired effects and individual perturbation conditions, respectively. Extended Data Table~\ref{tab:r6_scaling} reports checkpoint costs and training budgets.}
    \label{fig:cardioquery-r6}
\end{figure*}

CardioQuery learned diagnostically informative ECG representations even at the lowest of four pretraining data fractions tested (10\%, 25\%, 50\% and 100\% of the training corpus), while the advantage of greater model capacity for waveform prediction emerged as more pretraining data became available. At this lowest fraction, a linear probe fitted to the frozen 51M encoder achieved a 12-lead AUROC of 0.9040 on PTB-XL, compared with 0.8937 for Official CSFM Base (Fig.~\ref{fig:cardioquery-r6}a). For the 117M model, increasing the pretraining fraction from 10\% to 25\% raised 12-lead AUPRC from 0.7584 to 0.7707, close to the full-corpus value of 0.7725. For direct waveform prediction, the relative ranking of the two models changed with data availability. At 10\%, the 51M model had lower normalized RMSE on six of seven tasks. With the full corpus, the 117M model had lower normalized RMSE on all seven (Fig.~\ref{fig:cardioquery-r6}b and Supplementary Table~\ref{tab:s11}).

Benchmarking model capacity against hardware footprint demonstrates a clear accuracy--efficiency trade-off, where scaling to 51M delivers the sharpest gain-to-cost ratio while 117M offers incremental accuracy bounds. On a common validation subset, increasing model size from 3M to 51M reduced joint ECG--PPG-to-ABP RMSE from 20.54 to \(15.40~\mathrm{mmHg}\), while single-sample latency rose from 8.11 to \(9.05~\mathrm{ms}\). The 117M model further reduced RMSE to \(14.95~\mathrm{mmHg}\), with a latency of \(12.23~\mathrm{ms}\) and more than twice the peak GPU memory of the 51M model. Inference was measured on a single NVIDIA H100 GPU using bfloat16 precision and a batch size of one (Fig.~\ref{fig:cardioquery-r6}c and Extended Data Table~\ref{tab:r6_scaling}).

Evaluating test-time signal degradation uncovers a capacity-induced robustness paradox, establishing CardioQuery 51M as the optimal Pareto-efficient choice for deployment under noisy field conditions (Fig.~\ref{fig:cardioquery-r6}d; Supplementary Table~\ref{tab:s12}). While 117M achieved superior clean-input accuracy, it exhibited higher sensitivity to input perturbations (RMSE increased by 59.35\% from 16.28 to 25.94~mmHg across 18 conditions) compared to 3M (25.02\% increase from 20.94 to 26.18~mmHg). Under equal-weighted perturbation evaluation, CardioQuery 51M achieved the lowest overall mean RMSE for joint ABP prediction and ECG-to-PPG synthesis (0.9325 vs.\ 0.9922 at 117M) along with higher correlation retention.

\section{Discussion}

CardioQuery shows that pretraining a single query-conditioned encoder--decoder to recover missing cardiovascular waveforms also yields representations for clinical prediction from incomplete recordings. The same pretrained weights supported seven tasks spanning segment imputation, lead reconstruction and cross-modal synthesis. On held-out VitalDB patients, CardioQuery predicted arterial blood pressure (ABP) from ECG and PPG without fine-tuning, with a waveform RMSE close to that of a U-Net trained specifically for the task. Fine-tuning further reduced patient-level prediction error, with CardioQuery achieving lower error than U-Net and UniCardio for joint ABP prediction and lower error than CSFM Base and UniCardio for ECG-to-PPG synthesis (Fig.~\ref{fig:cardioquery-r2} and Supplementary Table~\ref{tab:s3}).

When sensor coverage is limited, the intended use determines whether to reconstruct a waveform or predict a clinical endpoint directly. For a diagnostic classifier trained on real 12-lead ECGs, completing the missing leads allowed the classifier to use information present in the available recordings. On PTB-XL, when only lead~II remained, the same fixed classifier retained higher diagnostic discrimination with CardioQuery reconstructions than with CSFM Base or U-Net. Lead reconstruction also transferred to two external cohorts, where leads predicted from leads~I and~II correlated with their recorded counterparts (Fig.~\ref{fig:cardioquery-r4}c,d). For direct clinical prediction, features from the frozen encoder supported ECG diagnosis with reduced lead coverage and blood pressure estimation from ECG or PPG alone (Fig.~\ref{fig:cardioquery-r4}a,b,e,f).

CardioQuery connects masked autoencoding with waveform synthesis by separating the measurements available to the model from the waveform it is asked to recover. In a standard masked autoencoder, the positions withheld from a recording define the reconstruction target. In a translator trained for a single signal pair, the training task determines the output. CardioQuery uses an observation mask to specify the available waveform samples and a structured query to identify the task, target modality, channel and time interval. Given the same eight-second segment of ECG lead~II, the pretrained decoder generated either PPG or ABP when only the target query changed (Fig.~\ref{fig:cardioquery-r1}c). Query interventions showed why this distinction matters. Mismatching the target modality and channel impaired prediction across all seven tasks, while removing the task-type cue had its largest effect on imputing short gaps within a partially observed waveform (Fig.~\ref{fig:cardioquery-r1}d). Making the requested waveform explicit during pretraining thus allows the same decoder to fill a gap, recover a missing lead or synthesise another modality at inference.

Physiological coupling provides a temporal reference across modalities, but its usefulness depends on which waveform is being recovered. Ventricular depolarisation precedes blood ejection and peripheral pulse arrival, so an ECG beat helps locate the ensuing pulse. In ECG-to-PPG synthesis and all three ABP prediction tasks, one-quarter of the learned cross-modal lag bias recovered most of the RMSE improvement obtained at full strength (Fig.~\ref{fig:cardioquery-r3}a). In the reverse direction, similar pulse arrival times can accompany different QRS morphologies, leaving timing alone insufficient to determine the shape of the preceding electrical beat. Here, restoring the full lag bias slightly increased RMSE and reduced waveform correlation at 51M, but slightly reduced RMSE and increased correlation at 117M (Fig.~\ref{fig:cardioquery-r3}b). Because the learned lag bias adds a content-independent offset preference directly to content-driven attention, amplifying a rigid timing preference in a smaller model (51M) can override content-based sensitivity to beat-varying pulse shapes when pulse transit times fluctuate across individuals. By contrast, higher capacity (117M) provides sufficient representational headroom to combine coarse cycle alignment from the lag bias with content-sensitive extraction of morphological cues. Attention-head ablations could test this explanation directly. The multiscale convolutional stem offers a useful comparison on the same inverse task. Encoding local pulse morphology at multiple time scales before attention improved PPG-to-ECG reconstruction over a linear input projection at both model scales, even though the effect of the timing bias changed direction (Fig.~\ref{fig:cardioquery-r3}d).

An open question is which clinically important features can be recovered in an individual patient when the measurements that best reveal them are unavailable. On PTB-XL, a fixed classifier retained greater diagnostic discrimination with CardioQuery reconstructions than with CSFM Base or U-Net when only lead~II remained. On two external cohorts, leads reconstructed from leads~I and~II also correlated with their recorded counterparts (Fig.~\ref{fig:cardioquery-r4}c,d). These findings leave open whether an ST-segment deviation most evident in an unrecorded precordial lead is reproduced in the correct lead of an individual tracing, or whether reconstruction introduces an apparent deviation in a lead that was normal. Continuous ABP prediction raises a related question about absolute pressure. On held-out patients, predicted and reference waveforms were strongly correlated, yet uncalibrated waveform RMSE exceeded \(16~\mathrm{mmHg}\) for joint ECG--PPG prediction (Table~\ref{tab:r2_crossmodal}). Patient-specific calibration reduced error on separate windows from the same individuals (Supplementary Table~\ref{tab:s4}), suggesting that individual differences in pressure level may contribute to the residual error. How long the benefit of calibration persists as vascular state changes remains open.

A blinded, lead-by-lead comparison with recorded 12-lead ECGs could quantify both missed and spurious ST-segment deviations. Those same annotations could then be used to test whether lead-level uncertainty estimates flag the reconstructions in which such errors occur. For ABP, repeated reference measurements across days, postures and recording devices, with changes in medication documented, could establish how the benefit of patient-specific calibration varies over time. Together, these evaluations would help establish when a suspected ECG finding warrants confirmation by recording the missing lead and when a blood pressure estimate requires renewed calibration.
\section{Methods}\label{sec:methods}

\subsection{Study design and conditional waveform reconstruction}

\begin{figure*}[p]
    \centering
    \includegraphics[
        width=\textwidth,
        trim=0bp 345bp 0bp 0bp,
        clip
    ]{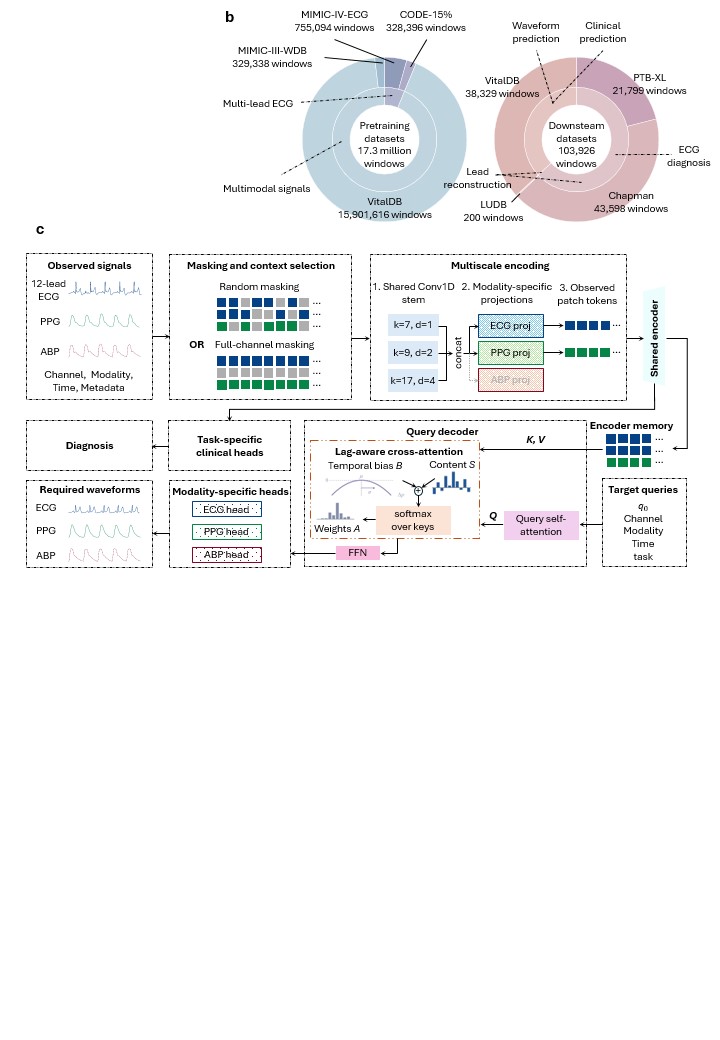}
    \caption{\textbf{Dataset composition and architecture of CardioQuery.}
    \textbf{b}, Pretraining used 17,314,444 eight-second waveform windows from MIMIC-III-WDB, MIMIC-IV-ECG, CODE-15\% and VitalDB. Downstream evaluation used PTB-XL, Chapman--Shaoxing--Ningbo, LUDB and a separately prepared VitalDB population. Downstream counts are processed ECG records or VitalDB windows before task-specific eligibility filtering.
    \textbf{c}, A task-dependent mask identifies the observations and the requested targets, illustrated for random-patch and full-channel masking. Hidden samples are zeroed before multiscale convolution. Modality-specific projections form 25-sample patch tokens. The encoder receives the observed tokens with their channel, modality, time and recording metadata. Each target query combines a learned query vector with embeddings for the requested channel, modality, patch position and task. In decoder cross-attention, content scores \(S\) and a learned temporal bias \(B\) determine the attention weights \(A\) used to aggregate encoder values. After query self-attention and cross-attention, a modality-specific output head predicts the requested waveform patches. For clinical prediction, a task-specific head reads pooled encoder features. ECG, electrocardiogram. PPG, photoplethysmogram. ABP, arterial blood pressure. \(k\), convolutional kernel size. \(d\), dilation.}
    \label{fig:cardioquery-methods}
\end{figure*}

CardioQuery learns to predict a requested cardiovascular waveform from the signals available in the same recording. During pretraining, one subset of the measured signals supplied the observations and another supplied the reference waveform for the requested output. For example, with ECG as the observation, a query could request a PPG waveform or an arterial blood pressure (ABP) waveform if the corresponding measurement was available. After pretraining, we used the decoder for waveform reconstruction and the encoder for clinical prediction. Figure~\ref{fig:cardioquery-methods} shows how the recordings, queries and model outputs relate to these two uses.

We partitioned each channel into non-overlapping 25-sample patches, giving 32 patches per eight-second channel. The observed context \(\mathcal C\) comprised the visible waveform patches with their channel, modality and temporal positions. The target queries \(\mathcal Q\) specified the channel, modality, patch position and task for the requested outputs. The shared encoder \(E_\theta\) mapped the context to a representation \(\mathbf H\). Given this representation and the queries, the conditional decoder \(D_\theta\) returned the predicted target samples \(\widehat{\mathbf Y}\). With \(\theta\) denoting the model parameters, prediction took the form
\begin{equation}
\mathbf H=E_{\theta}(\mathcal C),\qquad
\widehat{\mathbf Y}=D_{\theta}(\mathbf H,\mathcal Q),
\end{equation}
The observed and target patch sets were disjoint. We zeroed all hidden samples before convolution and passed only observed patch tokens to the encoder. This prevented the convolutional filters from reading a target sample while encoding its neighbours.

Seven choices of context and target defined the waveform tasks (Supplementary Table~\ref{tab:s1}). For random-patch imputation, we withheld 75\% of the available channel--patch positions, retaining at least one observed patch and one target patch. For full-channel reconstruction, we withheld up to three available channels across the entire window and retained at least one observed channel. For ECG-to-PPG prediction, all available ECG leads formed the context and PPG was the target. For PPG-to-ECG prediction, PPG formed the context and lead~II was the common ECG target across recordings. The remaining three tasks all predicted ABP, using all available ECG leads, PPG alone, or the available ECG leads together with PPG. A window was eligible for a task only when it contained both the required observations and a measured target.

\subsection{Encoding observed signals and decoding target queries}

The shared encoder extracts local morphology before combining evidence from different leads and modalities (Fig.~\ref{fig:cardioquery-methods}c). Three parallel one-dimensional convolutional branches used kernel sizes \((7,9,17)\), dilations \((1,2,4)\) and GELU activations. Their effective receptive fields covered 7, 17 and 65 samples, respectively. We concatenated the branch outputs and used modality-specific projections with kernel size and stride 25, followed by layer normalization. The convolutional filters were shared across channels. The projections mapped the resulting features into patch embeddings for ECG, PPG or ABP.

Each observed token combined the waveform embedding with embeddings for channel, modality and temporal position. Recording metadata encoded signal state, quality and sampling rate. For sampling rate \(f\), a two-layer projection with a tanh activation transformed \(\log_2(f/100)\). We packed the observed tokens with a learned classification token, masked padding and processed the sequence with pre-normalized Transformer encoder blocks and GELU feedforward layers. The final encoder outputs were layer-normalized. The decoder accessed these outputs as its memory. For clinical prediction, we averaged the encoded visible patch tokens, excluding padding and the classification token.

Each target query identified a waveform patch using its metadata alone. For channel \(c\), modality \(m\), temporal patch position \(p\) and task \(\tau\), the vector \(\mathbf q_{c,p,\tau}\) was the sum of a learned base vector \(\mathbf q_0\) and four learned embeddings. Superscripts \(\mathrm{ch},\mathrm{mod},\mathrm{pos},\mathrm{task}\) identify the channel, modality, patch-position and task embedding tables, respectively. Selecting the corresponding entries gives
\begin{equation}
\mathbf q_{c,p,\tau}=\mathbf q_0+
\mathbf e^{\mathrm{ch}}_c+\mathbf e^{\mathrm{mod}}_m+
\mathbf e^{\mathrm{pos}}_p+\mathbf e^{\mathrm{task}}_{\tau}.
\end{equation}
Queries first attended to one another and then to the encoder memory. A linear output head for the target modality mapped each decoded query to 25 samples at its requested location. Decoding was deterministic and non-autoregressive. Tasks requesting the same modality shared its output head. For example, the same ABP head was used whether ECG, PPG or both supplied the observations.

The cross-modal lag bias (CLB) allowed a query to give greater weight to observations at particular relative times. For query patch \(i\), context patch \(j\) and attention head \(h\), \(p_i-p_j\) is the target time relative to the observation, in patch units. For target modality \(m_i\) and observed modality \(m_j\), the bias was
\begin{equation}
B^{(h)}_{ij}=-\frac{\alpha}{2}
\left(\frac{(p_i-p_j)-\mu^{(h)}_{m_i,m_j}}
{\sigma^{(h)}_{m_i,m_j}}\right)^2
\mathbb I[m_i\ne m_j],
\end{equation}
where the indicator is one when the target and observed modalities differ. The multiplier \(\alpha\) scales this term before the model computes the attention weights
\begin{equation}
\mathbf A^{(h)}=\operatorname{softmax}
\left(\frac{\mathbf Q^{(h)}\mathbf K^{(h)\top}}{\sqrt{d_h}}
+\mathbf B^{(h)}+\mathbf M\right),
\end{equation}
Here \(\mathbf Q^{(h)}\) and \(\mathbf K^{(h)}\) are the projected queries and keys, \(d_h\) is the head dimension, and \(\mathbf B^{(h)}\) collects the pairwise biases. The mask \(\mathbf M\) excludes padded memory positions. The softmax across context positions gives the weights \(\mathbf A^{(h)}\) applied to their values. Each head learned a centre \(\mu=8\tanh(a)\) and a width \(\sigma=\operatorname{softplus}(b)+0.25\) for each ordered modality pair, with trainable parameters \(a\) and \(b\). To reflect the ordering of electrical activation and peripheral pulsation, initial centres across heads spanned 0.5--1.5 patches for an ECG observation and a PPG or ABP target, and \(-1.5\) to \(-0.5\) patches for a PPG observation and an ECG target. Other centres started at zero. We initialized the softplus term to four patches, giving an initial width of 4.25 patches after the additive offset. This width set the initial spread of the attention preference. The bias was zero for same-modality attention and for the classification token. The learned centres and widths were shared across recordings, while the content scores depended on the observed waveform. Pretraining used \(\alpha=1\). The inference intervention in Fig.~\ref{fig:cardioquery-r3} varies this same multiplier.

The 51M and 117M models both used an encoder and decoder width of 768. The 51M model had six encoder layers, three decoder layers, eight attention heads and a feedforward width of 1,024. The 117M model had twelve encoder layers, two decoder layers, twelve heads and a feedforward width of 3,072. Attention and embedding dropout were 0.1. The capacity analyses also included a 3.02M model (Supplementary Table~\ref{tab:s6}).

\subsection{Data sources and cohort construction}

We chose the pretraining sources for the waveform relationships they could supply (Fig.~\ref{fig:cardioquery-methods}b). Multilead diagnostic ECGs from MIMIC-IV-ECG and CODE-15\% supplied simultaneous views of cardiac electrical activity for within-ECG reconstruction. Monitoring records from MIMIC-III-WDB and VitalDB supplied combinations of ECG, PPG and ABP for learning relationships between electrical, peripheral pulse and arterial pressure waveforms.~\cite{gow2023mimicivecg,ribeiro2021code15,moody2020mimic3wdb,lee2022vitaldb} We paired measurements only within the same recording and time window. Across datasets, corresponding channels shared a channel identity and temporal grid. Availability was recorded separately for each window, so a recording without ABP could still supply ECG or PPG targets.

The pretraining inventory contained 18,225,731 eight-second windows. The development protocol specified a seeded permutation of manifest rows (seed 42, validation fraction 0.05) and separation of the training and validation sets at the patient or case level. This split defined the pretraining development and native-prediction evaluation populations. Source-qualified patient, case or record identifiers were retained for clustered statistical analyses. Dataset and split counts are provided in Supplementary Tables~\ref{tab:s10} and~\ref{tab:s11}.

The clinical cohorts supplied complementary evaluations. PTB-XL and Chapman--Shaoxing--Ningbo provided ECG diagnosis labels, Chapman and LUDB provided external references for missing leads, and a separate VitalDB population supplied perioperative waveforms and blood pressure endpoints.~\cite{Wagner2020PTBXL,Zheng2022ECGArrhythmia,Kalyakulina2021LUDB} In PTB-XL, the supplied stratification folds defined training (folds 1--8), validation (fold 9) and testing (fold 10). Records were eligible for diagnosis if they carried at least one of the five diagnostic superclass labels, yielding 2,158 test records from 1,877 patients. All displayed PTB-XL diagnosis models were evaluated on this common test cohort, including ECGFounder after alignment of its saved record-level predictions.

Chapman--Shaoxing--Ningbo contributed 43,598 records. For diagnostic classification, we kept duplicate waveform groups in the same partition and assigned groups to training, validation or testing and an approximately 80/10/10 allocation. The diagnostic targets were the 45 native SNOMED codes present in at least 100 training records. Chapman also supplied external reference waveforms for lead reconstruction. LUDB contributed 200 records for external reconstruction and evaluation against annotated ECG landmarks.

VitalDB patients used for downstream analysis were isolated from the pretraining population. The downstream VitalDB manifest contained 38,329 eight-second windows, divided into training, validation and test windows. Eligibility for individual endpoints was applied after this split. We used existing de-identified recordings under the access conditions of each source.

\subsection{Window construction and signal preprocessing}

We placed the heterogeneous recordings on a common time grid so that a patch represented the same duration in every modality. Pretraining waveforms were resampled to 100\,Hz. Each eight-second window contained 800 samples per channel. A diagnostic ECG contributed an eight-second segment. For continuous monitoring records, we extracted windows on the recorded time axis using a 30-s stride and at most 64 windows per record in MIMIC-III-WDB, and a 4-s stride in VitalDB. Integer sampling-rate conversions used polyphase resampling, with Fourier resampling available for other rate ratios. Both routes used the same 100-Hz output grid. The common channel order was I, II, III, aVR, aVL, aVF, V1--V6, PPG and ABP. Unavailable channels were filled with zeros and marked inactive in the availability mask.

For each pretraining ECG and PPG channel, we replaced non-finite samples with the median of the finite samples where available. We centred each window on its channel median and used the channel's interquartile range divided by 1.349 as the scale. This factor expresses the interquartile range on a standard-deviation scale for a normal reference distribution. When the interquartile range was negligible, we used the window standard deviation with source-specific safeguards against division by a near-zero scale. We clipped normalized amplitudes to \([-8,8]\) to limit the influence of extreme values. Channels failing the finite-value or variability checks were marked unavailable. For measured ABP \(x\) in mmHg, pretraining and native evaluation used the fixed affine transformation \((x-80)/25\). The offset and scale were protocol constants, so we could recover pressure in mmHg without estimating either quantity from the hidden target.

For downstream comparisons, all models within a given protocol received the same recorded interval. For the common eight-second clinical input, we cropped the recording before filtering and normalization, resampled it to 100\,Hz, cleaned each channel with the corresponding NeuroKit2 function (\emph{ecg\_clean} or \emph{ppg\_clean}) and standardized it by subtracting its own eight-second mean and dividing by its standard deviation with a near-zero safeguard.~\cite{Makowski2021NeuroKit2} For PTB-XL, Chapman and LUDB, the eight-second segment began at 1\,s and ended at 9\,s. Native external lead reconstruction used the robust pretraining amplitude convention, and reconstruction after source-domain adaptation used the standardized clinical input. For the four-second VitalDB benchmark, each preprocessed eight-second window supplied two 400-sample contexts. Each forward pass received one half, with preprocessing inherited from its original eight-second window. The four-second benchmark specified \((x-100)/50\) for adapted ABP models. The offset and scale were fixed across patients in that protocol. Direct CardioQuery predictions retained the inverse transformation associated with their pretraining scale.

\subsection{Multitask pretraining}

We balanced the data sources before selecting a waveform task. Each training draw selected one of the four sources with probability 0.25 and sampled a window uniformly with replacement from that source. Within that window, we sampled one eligible task using relative weights \((1,1,2,2,2,2,3)\) for random-patch imputation, full-channel reconstruction, ECG-to-PPG, PPG-to-ECG, ECG-to-ABP, PPG-to-ABP and joint ECG--PPG-to-ABP prediction, respectively. We retained all context patches available under that task. The weights determined how often an eligible task was drawn. Each sampled target then contributed to the same reconstruction objective.

The objective penalized errors in sample amplitude, changes between adjacent samples and frequency content within each target patch. For a measured patch \(\mathbf y\) and its prediction \(\widehat{\mathbf y}\) of length \(P=25\), the loss was
\begin{align}
\ell={}&\operatorname{mean}|\widehat{\mathbf y}-\mathbf y|
+\operatorname{mean}(\widehat{\mathbf y}-\mathbf y)^2\\
&+0.1\operatorname{mean}|\Delta\widehat{\mathbf y}-\Delta\mathbf y|
+0.1\operatorname{mean}\left|
|\mathcal F_P(\widehat{\mathbf y})|-|\mathcal F_P(\mathbf y)|\right|,
\end{align}
where \(\Delta\) is the adjacent-sample difference within the patch and \(\mathcal F_P\) is the orthonormal real Fourier transform. The first two terms penalize absolute and squared amplitude error. The fixed coefficients of 0.1 give the difference and spectral terms smaller nominal weights than the amplitude terms. We averaged the loss over the requested target patches in each minibatch.

Both principal models used AdamW with weight decay 0.05, \(\beta_1=0.9\), \(\beta_2=0.95\) and gradient-norm clipping at 1.0. Training comprised 100 sampled epochs of 192,000 window draws, for 19.2 million nominal draws at an effective global batch size of 256. The 51M model used a learning rate of \(2\times10^{-4}\), five warm-up epochs and cosine decay towards \(2\times10^{-5}\). The 117M model used \(10^{-4}\), ten warm-up epochs and decay towards \(10^{-5}\). Both used bfloat16, gradient accumulation and activation checkpointing across two GPUs. We selected the checkpoint with the lowest validation reconstruction objective using reproducible task sampling. Each scale used one pretrained initialization. Repeated downstream fits reused that pretrained checkpoint.

\subsection{Waveform evaluation before and after task adaptation}

Direct evaluation asked whether a new context and target query were sufficient to invoke each waveform task with the pretrained weights fixed. We applied each checkpoint to all seven tasks on the full development-validation inventory, using only eligible windows for each task. Comparisons across models and interventions used the same masks and target identities unless the query identity itself was the intervention. For native ABP prediction, we converted model outputs to mmHg using the fixed inverse of the pretraining transformation.

To measure the gain from task adaptation, we evaluated direct and fine-tuned predictions on the same four-second VitalDB inputs from held-out patients. ECG-to-PPG and PPG-to-ECG lead~II prediction each had 7,664 test contexts from 469 patients. Joint ECG--PPG-to-ABP prediction required a measured ABP reference, yielding 3,100 contexts from 258 patients. On this VitalDB benchmark, we compared CardioQuery with the released CSFM Base and UniCardio checkpoints and a supervised U-Net trained from random initialization.~\cite{Gu2026CSFM,Chen2026UniCardio} Each model received the same measured input channels over the same four seconds. Input adapters mapped those observations to each model's sampling grid and padding convention. CardioQuery used its existing decoder, CSFM used a dense waveform prediction head and UniCardio used its conditional diffusion architecture. All available model parameters were eligible for updating in the task-specific fits.

Each task used three fit seeds, a batch size of 4 and up to 20 epochs. We used AdamW with weight decay 0.05 and evaluated learning rates \(\{10^{-5},3\times10^{-5},10^{-4}\}\). The validation set determined the checkpoint and learning rate, with early-stopping patience of eight epochs. Deterministic models minimized waveform mean squared error (MSE). UniCardio minimized its diffusion noise-prediction objective, with fixed validation noise for model selection. At test time, its prediction was the mean of eight samples from its 50-step DDPM sampler. For the frozen CardioQuery condition, we decoded ABP using the pretrained scale on these same test contexts. Adapted models used the benchmark scale. Supplementary Methods describe the adapters and the separate within-patient calibration analysis.

On PTB-XL, the downstream readout for waveform recovery was a diagnostic classifier operating on completed ECGs. On the PTB-XL training folds, we adapted the reconstructor to predict the ten missing leads from leads~I and~II. We combined the two recorded leads with the predicted leads to form a twelve-lead ECG. A ResNet trained on real twelve-lead training ECGs was then held fixed, with the same diagnostic thresholds, while it classified complete recordings, recordings with the missing leads zero-filled, and reconstructed recordings. In a separate experiment, we trained a new ResNet from random initialization on reconstructed training ECGs and selected it on reconstructed validation ECGs. To test the effect of poorer input quality on diagnostic utility, we added Gaussian noise at a signal-to-noise ratio of 20 or 10\,dB. In a separate lead-loss condition, we set lead~I to zero before reconstruction. These perturbations were evaluated with the fixed classifier.

We compared predicted and recorded leads on all 43,598 valid Chapman records and all 200 LUDB records. Neither cohort was used to train or select the reconstruction models. The Chapman diagnostic probes used the separate partitions described above. For direct inference, the native pretrained model received either leads~I and~II or the six limb leads. Models adapted on PTB-XL received leads~I and~II. We scored the withheld leads in robust-normalized units for native models and standardized units for models adapted on PTB-XL. Comparisons of reconstruction errors used the corresponding amplitude convention. On LUDB, we also computed amplitude MAE and MSE within cardiologist-annotated P, QRS and T intervals. We matched predicted QRS peaks to annotated peaks by one-to-one minimum-distance assignment with a 50-ms tolerance and recorded detection F1 and processing failures separately.

\subsection{Clinical prediction from encoder representations}

For direct clinical prediction we fitted heads to encoder features. We used PTB-XL and Chapman for diagnosis because both cohorts paired multilead ECGs with diagnostic labels, allowing the same probe protocol to be evaluated as leads were removed. On PTB-XL and Chapman--Shaoxing--Ningbo we supplied the twelve leads, the six limb leads or leads~I and~II, froze the encoder and fitted a linear multilabel classifier to the pooled features. Features were standardized using training-set means and standard deviations. The pretrained comparators were CSFM Base and the ECG-specific model ECGFounder. A supervised ResNet was trained separately from scratch with the same lead configurations. ECGFounder used its released single-lead or twelve-lead encoder as appropriate to the inputs. Supplementary Methods describe the model-specific input transformations.

Diagnostic probes minimized binary cross-entropy with positive-class weights calculated from the training labels. We used three fit seeds, up to 60 epochs, learning rates \(\{10^{-4},3\times10^{-4},10^{-3}\}\), AdamW weight decay \(10^{-4}\) and early-stopping patience of twelve epochs. Validation AUROC determined model selection. For F1, each class threshold was selected on the validation predictions over 0.01 to 0.99 in steps of 0.01. The supervised diagnostic references used validation-based learning-rate selection.

VitalDB supplied the measured arterial pressure and clinical labels for these evaluations. For frozen single-modality transfer, only a linear head was trained on pooled ECG-only or PPG-only features. The PPG-specific comparator was PaPaGei-S. Each reference ABP window supplied systolic blood pressure (SBP) from its 95th percentile, diastolic blood pressure (DBP) from its 5th percentile and mean arterial pressure (MAP) from its mean. Regression targets were standardized using training labels and fitted with MSE. Age, body mass index (BMI) and sex analyses applied the recorded eligibility filters for their respective labels before fitting.

In a separate task-adaptation protocol on the same downstream splits, models estimated SBP, DBP and MAP from ECG, and demographic tasks used ECG and PPG jointly. The clinical regression fits updated both the encoder and a linear head using training-label normalization and MSE. Sex classification used binary cross-entropy. Fits used up to 20 epochs and learning rates \(\{3\times10^{-5},10^{-4},3\times10^{-4}\}\), with selection on validation performance. The waveform arm of this protocol evaluated ECG lead~II reconstructed from PPG.

\subsection{Inference-time interventions and retrained architectural ablations}

We tested how the trained decoder used the query by changing one component of the inference procedure at a time. To remove task-type information, we subtracted the task embedding from each target query. To mismatch target identity, we replaced the channel embedding with that of the next channel modulo 16 and cyclically shifted the ECG, PPG and ABP modality embeddings. The observed waveforms, target positions, task assignments, selected output head and lag-mask construction were held fixed. Predictions were scored against the original reference waveform.

To test dependence on temporal conditioning, we fixed the pretrained weights and multiplied the cross-modal lag bias in equation~(3) by \(\alpha\in\{0,0.25,0.5,1\}\). This changed how strongly relative time contributed to the attention score for the same observations and queries. The learned centres and widths were held fixed. To assess the contribution of the architecture across training and prediction, we separately retrained models after removing the temporal bias or replacing the multiscale stem with modality-specific linear patch projections. Each condition used one checkpoint and the same 100-epoch schedule, 192,000 draws per epoch and global batch size of 256. Retrained variants used four GPUs, and the principal models used two. The linear-stem variants had fewer parameters (Supplementary Table~\ref{tab:s6}).

\subsection{Pretraining data, model capacity and input perturbations}

To separate pretraining data availability from training budget, we constructed nested training subsets at nominal source-group fractions of 10\%, 25\%, 50\% and 100\%. Within each data source, we used seed 20260913 to generate a reproducible ordering of groups shared by both model scales. Selecting a group included all its training rows. The validation rows were held fixed, and the realized fractions of windows could differ slightly from the nominal fractions of groups (Supplementary Table~\ref{tab:s11}). Both the 51M and 117M models used 100 sampled epochs of 192,000 draws at every fraction. A smaller subset therefore gave each retained window more opportunities to be sampled.

We compared the available 3M, 51M and 117M checkpoints on a common capped validation subset. The 3M checkpoint was selected at epoch 49, and the 51M and 117M models completed 100 sampled epochs. For joint ECG--PPG-to-ABP prediction, we measured forward-pass resource requirements on an NVIDIA H100 with bfloat16 precision and a batch size of one. Measurements comprised profiler FLOPs, synchronized latency after warm-up, throughput and peak allocated CUDA memory. The timing covered the model forward pass and excluded preprocessing and data transfer.

To measure sensitivity to input quality and sensor availability, we perturbed the observed waveforms and scored predictions against the original, unperturbed targets. Conditions included added noise or drift, amplitude clipping, removal of contiguous samples, temporal shifts and loss of a lead or a modality, as applicable to each task. Here the outcomes were waveform errors and correlations. The PTB-XL noise and lead-loss experiment instead evaluated the diagnostic classifier on the completed ECG. Each condition was compared with clean input on the same eligible targets. The summary for each task weighted its eligible perturbation conditions equally. Supplementary Table~\ref{tab:s12}, part~B, gives the perturbations and their severities.

\subsection{Evaluation metrics}

We evaluated waveform predictions only at the requested target positions, using MSE, mean absolute error (MAE), root mean squared error (RMSE) and Pearson correlation coefficient (PCC). For native prediction, we averaged MSE across waveforms before taking the square root to obtain RMSE and averaged the waveform-level PCC values. We also reported ABP errors in mmHg after applying the inverse normalization.

For multilabel diagnosis, we reported macro-averaged area under the receiver operating characteristic curve (AUROC), average precision (AUPRC), F1 and expected calibration error (ECE). For each class, we divided predicted probabilities into ten equal-width bins, computed the absolute difference between the mean predicted probability and observed prevalence in each bin, and averaged these differences weighted by the fraction of records in the bin. For scalar regression, we reported MAE, RMSE and \(R^2\). We evaluated SBP, DBP and MAP separately and gave the three endpoints equal weight in summaries across pressure outcomes.

\subsection{Paired comparisons and statistical inference}

All model comparisons paired predictions on the same records and, for waveform tasks, at the same target channels and positions. For clinical analyses, the patient was the unit used to account for repeated observations. For native waveform analyses, clusters were defined by the patient, case or record identifier available within each source. Where three downstream fits were available, their mean and sample standard deviation describe variation across fits conditional on the pretrained weights.

The primary comparisons on the four-second VitalDB benchmark gave each patient equal weight. We averaged window MSE within each patient, then averaged paired differences across patients and fits. Figure~\ref{fig:cardioquery-r2} also reports window-weighted RMSE and mean waveform PCC, which give more weight to patients with more eligible windows. For native prediction, inference accounted for within-source clustering. Comparisons with retrained ablations used paired differences in group-mean waveform performance.

All hypothesis tests were two-sided. We applied Holm correction within each comparison family and used adjusted \(P<0.05\) as the significance threshold. Confidence intervals were unadjusted unless otherwise specified. Supplementary Note~\ref{note:statistics} gives the estimators, interval procedures and correction families for each analysis.

\backmatter

\clearpage
\begingroup
\small
\setlength{\tabcolsep}{3pt}
\renewcommand{\arraystretch}{1.12}
\setlength{\LTleft}{0pt}
\setlength{\LTright}{0pt}
\setlength{\LTcapwidth}{\linewidth}
\renewcommand{\theHtable}{T1.0}
\begin{longtable}{@{}>{\raggedright\arraybackslash}p{\dimexpr0.270000\linewidth-2\tabcolsep\relax}>{\raggedright\arraybackslash}p{\dimexpr0.120000\linewidth-2\tabcolsep\relax}>{\raggedright\arraybackslash}p{\dimexpr0.200000\linewidth-2\tabcolsep\relax}>{\raggedright\arraybackslash}p{\dimexpr0.200000\linewidth-2\tabcolsep\relax}>{\raggedright\arraybackslash}p{\dimexpr0.210000\linewidth-2\tabcolsep\relax}@{}}
\caption{Cross-modal prediction with direct inference and task adaptation.}\label{tab:r2_crossmodal}\\
\toprule
\multicolumn{5}{@{}p{\linewidth}@{}}{\textbf{Direct inference and task adaptation}}\\
Model & Training & RMSE & MAE & PCC \\
\midrule\endfirsthead
\multicolumn{5}{@{}l}{\footnotesize Table~\thetable\ (continued)}\\
\toprule
Model & Training & RMSE & MAE & PCC \\
\midrule\endhead
\midrule\multicolumn{5}{r@{}}{\footnotesize Continued on next page}\\\endfoot
\bottomrule\endlastfoot
\multicolumn{5}{@{}p{\linewidth}@{}}{\textbf{ECG $\to$ PPG (469 patients; 7,664 windows)}}\\*
CQ 51M & Direct & 0.7783 & 0.5529 & 0.6444 \\
CQ 117M & Direct & 0.7919 & 0.5629 & 0.6420 \\
CSFM & Adapted & $0.6512\pm0.0008$ & $0.4046\pm0.0010$ & $0.7280\pm0.0010$ \\
U-Net & Scratch & $0.6413\pm0.0012$ & $0.4021\pm0.0006$ & $0.7338\pm0.0008$ \\
UniCardio (adapted) & Adapted & $0.6790\pm0.0017$ & $0.4324\pm0.0021$ & $0.7001\pm0.0029$ \\
CQ 51M & Adapted & $0.6417\pm0.0002$ & $0.4023\pm0.0012$ & $0.7319\pm0.0010$ \\
CQ 117M & Adapted & $0.6408\pm0.0019$ & $0.4022\pm0.0010$ & $0.7304\pm0.0013$ \\
\multicolumn{5}{@{}p{\linewidth}@{}}{\textbf{ECG + PPG $\to$ ABP (258 patients; 3,100 windows)}}\\*
CQ 51M & Direct & 17.1997 & 11.6205 & 0.9072 \\
CQ 117M & Direct & 17.0513 & 11.3606 & 0.9082 \\
CSFM & Adapted & $16.7984\pm0.1206$ & $11.2866\pm0.1216$ & $0.9185\pm0.0018$ \\
U-Net & Scratch & $17.0040\pm0.0481$ & $11.5328\pm0.0718$ & $0.9109\pm0.0022$ \\
UniCardio (adapted) & Adapted & $17.3358\pm0.0691$ & $11.8017\pm0.0769$ & $0.9195\pm0.0007$ \\
CQ 51M & Adapted & $16.5370\pm0.0931$ & $11.0876\pm0.1879$ & $0.9201\pm0.0005$ \\
CQ 117M & Adapted & $16.6418\pm0.1492$ & $11.1106\pm0.1302$ & $0.9206\pm0.0009$ \\
\multicolumn{5}{@{}p{\linewidth}@{}}{\textbf{PPG $\to$ ECG II (469 patients; 7,664 windows)}}\\*
CQ 51M & Direct & 1.0893 & 0.7253 & 0.3102 \\
CQ 117M & Direct & 1.1092 & 0.7380 & 0.2723 \\
CSFM & Adapted & $0.8804\pm0.0011$ & $0.5355\pm0.0015$ & $0.4402\pm0.0030$ \\
U-Net & Scratch & $0.8725\pm0.0012$ & $0.5304\pm0.0012$ & $0.4504\pm0.0021$ \\
UniCardio (adapted) & Adapted & $0.9272\pm0.0018$ & $0.5716\pm0.0026$ & $0.3805\pm0.0032$ \\
CQ 51M & Adapted & $0.8811\pm0.0015$ & $0.5329\pm0.0008$ & $0.4408\pm0.0012$ \\
CQ 117M & Adapted & $0.8799\pm0.0022$ & $0.5339\pm0.0008$ & $0.4417\pm0.0020$ \\
\end{longtable}
\noindent{\footnotesize All conditions use the same 4-s contexts and held-out benchmark within each task. Adapted and scratch-trained values are means $\pm$ sample SD across three downstream fits (seeds 42, 123 and 2026). Direct inference uses one pretrained checkpoint per scale. RMSE and MAE are in mmHg for ABP and normalized amplitude units for ECG/PPG; PCC is dimensionless. Patient-paired MSE contrasts are reported in Supplementary Table~\ref{tab:s3}.\par}\medskip
\noindent{\footnotesize CQ, CardioQuery. CSFM, Official CSFM Base.\par}
\endgroup

\clearpage\setcounter{table}{0}\renewcommand{\tablename}{Extended Data Table}
\renewcommand{\theHtable}{ed.\arabic{table}}
\clearpage
\begingroup
\small
\setlength{\tabcolsep}{3pt}
\renewcommand{\arraystretch}{1.12}
\setlength{\LTleft}{0pt}
\setlength{\LTright}{0pt}
\setlength{\LTcapwidth}{\linewidth}
\renewcommand{\theHtable}{ED1.0}
\begin{longtable}{@{}>{\raggedright\arraybackslash}p{\dimexpr0.340000\linewidth-2\tabcolsep\relax}>{\raggedright\arraybackslash}p{\dimexpr0.220000\linewidth-2\tabcolsep\relax}>{\raggedright\arraybackslash}p{\dimexpr0.220000\linewidth-2\tabcolsep\relax}>{\raggedright\arraybackslash}p{\dimexpr0.220000\linewidth-2\tabcolsep\relax}@{}}
\caption{Diagnostic transfer with full and two-lead inputs.}\label{tab:r4_diagnosis}\\
\toprule
\multicolumn{4}{@{}p{\linewidth}@{}}{\textbf{PTB-XL and Chapman}}\\
Model & Macro AUROC & Macro AUPRC & ECE \\
\midrule\endfirsthead
\multicolumn{4}{@{}l}{\footnotesize Extended Data Table~\thetable\ (continued)}\\
\toprule
Model & Macro AUROC & Macro AUPRC & ECE \\
\midrule\endhead
\midrule\multicolumn{4}{r@{}}{\footnotesize Continued on next page}\\\endfoot
\bottomrule\endlastfoot
\multicolumn{4}{@{}p{\linewidth}@{}}{\textbf{PTB-XL; 12-lead}}\\*
CQ 51M & $0.9060\pm0.0011$ & $0.7657\pm0.0034$ & $0.0968\pm0.0036$ \\
CQ 117M & $0.9065\pm0.0005$ & $0.7727\pm0.0016$ & $0.0953\pm0.0039$ \\
CSFM & $0.8937\pm0.0001$ & $0.7419\pm0.0006$ & $0.1015\pm0.0010$ \\
ECGFounder & $0.9094\pm0.0006$ & $0.7689\pm0.0018$ & $0.1437\pm0.0018$ \\
ResNet & $0.9044\pm0.0024$ & $0.7655\pm0.0025$ & $0.1029\pm0.0006$ \\
\multicolumn{4}{@{}p{\linewidth}@{}}{\textbf{PTB-XL; I--II}}\\*
CQ 51M & $0.8762\pm0.0006$ & $0.7116\pm0.0020$ & $0.1230\pm0.0062$ \\
CQ 117M & $0.8766\pm0.0003$ & $0.7151\pm0.0001$ & $0.1282\pm0.0026$ \\
CSFM & $0.8624\pm0.0007$ & $0.6752\pm0.0025$ & $0.1213\pm0.0058$ \\
ECGFounder & $0.8654\pm0.0001$ & $0.6900\pm0.0009$ & $0.1685\pm0.0090$ \\
ResNet & $0.8733\pm0.0021$ & $0.7147\pm0.0038$ & $0.1180\pm0.0083$ \\
\multicolumn{4}{@{}p{\linewidth}@{}}{\textbf{Chapman; 12-lead}}\\*
CQ 3M & $0.9244\pm0.0001$ & $0.3252\pm0.0004$ & $0.1861\pm0.0003$ \\
CQ 51M & $0.9449\pm0.0004$ & $0.3855\pm0.0019$ & $0.1691\pm0.0102$ \\
CQ 117M & $0.9468\pm0.0001$ & $0.4018\pm0.0013$ & $0.1435\pm0.0039$ \\
CSFM & $0.9460\pm0.0003$ & $0.4270\pm0.0014$ & $0.2430\pm0.0082$ \\
ECGFounder & $0.9496\pm0.0014$ & $0.4489\pm0.0060$ & $0.3571\pm0.0148$ \\
ResNet & $0.9465\pm0.0026$ & $0.4139\pm0.0050$ & $0.0799\pm0.0153$ \\
\multicolumn{4}{@{}p{\linewidth}@{}}{\textbf{Chapman; I--II}}\\*
CQ 3M & $0.8987\pm0.0004$ & $0.2909\pm0.0029$ & $0.2275\pm0.0102$ \\
CQ 51M & $0.9166\pm0.0004$ & $0.3597\pm0.0008$ & $0.2745\pm0.0035$ \\
CQ 117M & $0.9162\pm0.0005$ & $0.3565\pm0.0051$ & $0.2956\pm0.0262$ \\
CSFM & $0.9188\pm0.0005$ & $0.3824\pm0.0024$ & $0.3244\pm0.0071$ \\
ECGFounder & $0.9170\pm0.0012$ & $0.3987\pm0.0039$ & $0.3888\pm0.0025$ \\
ResNet & $0.9166\pm0.0023$ & $0.3734\pm0.0028$ & $0.1122\pm0.0242$ \\
\end{longtable}
\noindent{\footnotesize Values are means $\pm$ sample SD across three downstream fits. PTB-XL uses the same 2,158 records from 1,877 patients for all five models, including aligned ECGFounder probabilities. Chapman results use 4,358 records from 4,351 groups. ECE averages class-specific errors over ten equal-width probability bins. ECGFounder results from its original 2,198-record PTB-XL export are retained separately in the accompanying Excel workbook.\par}\medskip
\noindent{\footnotesize Six-limb-lead results are reported in Supplementary Table~\ref{tab:s7}.\par}
\endgroup
\clearpage
\begingroup
\small
\setlength{\tabcolsep}{3pt}
\renewcommand{\arraystretch}{1.12}
\setlength{\LTleft}{0pt}
\setlength{\LTright}{0pt}
\setlength{\LTcapwidth}{\linewidth}
\renewcommand{\theHtable}{ED2.0}
\begin{longtable}{@{}>{\raggedright\arraybackslash}p{\dimexpr0.135000\linewidth-2\tabcolsep\relax}>{\raggedright\arraybackslash}p{\dimexpr0.150000\linewidth-2\tabcolsep\relax}>{\raggedright\arraybackslash}p{\dimexpr0.180000\linewidth-2\tabcolsep\relax}>{\raggedright\arraybackslash}p{\dimexpr0.150000\linewidth-2\tabcolsep\relax}>{\raggedright\arraybackslash}p{\dimexpr0.170000\linewidth-2\tabcolsep\relax}>{\raggedright\arraybackslash}p{\dimexpr0.215000\linewidth-2\tabcolsep\relax}@{}}
\caption{Model capacity, joint ABP prediction and inference cost.}\label{tab:r6_scaling}\\
\toprule
\multicolumn{6}{@{}p{\linewidth}@{}}{\textbf{H100 inference; bfloat16; batch size one}}\\
Model & Parameters (M) & ABP RMSE (mmHg) & Latency (ms) & Peak memory (MB) & GFLOPs/sample \\
\midrule\endfirsthead
\multicolumn{6}{@{}l}{\footnotesize Extended Data Table~\thetable\ (continued)}\\
\toprule
Model & Parameters (M) & ABP RMSE (mmHg) & Latency (ms) & Peak memory (MB) & GFLOPs/sample \\
\midrule\endhead
\midrule\multicolumn{6}{r@{}}{\footnotesize Continued on next page}\\\endfoot
\bottomrule\endlastfoot
\multicolumn{6}{@{}p{\linewidth}@{}}{\textbf{Joint ECG + PPG to ABP; H100, bfloat16, batch size one}}\\*
CQ 3M & 3.02 & 20.54 & 8.11 & 63.8 & 1.65 \\
CQ 51M & 51.07 & 15.40 & 9.05 & 534.9 & 23.64 \\
CQ 117M & 117.09 & 14.95 & 12.23 & 1181.9 & 73.89 \\
\end{longtable}
\noindent{\footnotesize Measurements are for joint ABP inference on one NVIDIA H100 at batch size one. RMSE was evaluated on a common subset of 3,588 windows from 204 groups. Each row describes one checkpoint. The 3M model completed 49 sampled epochs (9,408,000 training draws), and the two larger models each completed 100 (19,200,000 draws).\par}
\endgroup

\clearpage\setcounter{table}{0}\renewcommand{\tablename}{Supplementary Table}
\renewcommand{\theHtable}{supp.\arabic{table}}
\clearpage
\begingroup
\small
\setlength{\tabcolsep}{3pt}
\renewcommand{\arraystretch}{1.12}
\setlength{\LTleft}{0pt}
\setlength{\LTright}{0pt}
\setlength{\LTcapwidth}{\linewidth}
\renewcommand{\theHtable}{S1.0}
\begin{longtable}{@{}>{\raggedright\arraybackslash}p{\dimexpr0.120000\linewidth-2\tabcolsep\relax}>{\raggedright\arraybackslash}p{\dimexpr0.220000\linewidth-2\tabcolsep\relax}>{\raggedright\arraybackslash}p{\dimexpr0.220000\linewidth-2\tabcolsep\relax}>{\raggedright\arraybackslash}p{\dimexpr0.220000\linewidth-2\tabcolsep\relax}>{\raggedright\arraybackslash}p{\dimexpr0.220000\linewidth-2\tabcolsep\relax}@{}}
\caption{Direct waveform prediction and task definitions.}\label{tab:s1}\\
\toprule
\multicolumn{5}{@{}p{\linewidth}@{}}{\textbf{A. Seven-task direct inference}}\\
Scale & RMSE & MAE & PCC & SNR (dB) \\
\midrule\endfirsthead
\multicolumn{5}{@{}l}{\footnotesize Supplementary Table~\thetable\ (continued)}\\
\toprule
Scale & RMSE & MAE & PCC & SNR (dB) \\
\midrule\endhead
\midrule\multicolumn{5}{r@{}}{\footnotesize Continued on next page}\\\endfoot
\bottomrule\endlastfoot
\multicolumn{5}{@{}p{\linewidth}@{}}{\textbf{Random-patch imputation; 63,653 groups, 2,903,549 waveforms}}\\*
51M & 0.7798 & 0.3689 & 0.8601 & 9.769 \\
117M & 0.7789 & 0.3693 & 0.8605 & 9.790 \\
\multicolumn{5}{@{}p{\linewidth}@{}}{\textbf{Full-channel reconstruction; 63,653 groups, 1,534,966 waveforms}}\\*
51M & 1.0950 & 0.5913 & 0.7275 & 5.868 \\
117M & 1.0911 & 0.5885 & 0.7307 & 5.879 \\
\multicolumn{5}{@{}p{\linewidth}@{}}{\textbf{ECG $\to$ PPG; 6,971 groups, 854,060 waveforms}}\\*
51M & 0.7720 & 0.4324 & 0.7759 & 6.889 \\
117M & 0.7687 & 0.4298 & 0.7781 & 6.950 \\
\multicolumn{5}{@{}p{\linewidth}@{}}{\textbf{PPG $\to$ ECG II; 6,942 groups, 852,926 waveforms}}\\*
51M & 1.5816 & 0.9277 & 0.4702 & 1.712 \\
117M & 1.5749 & 0.9220 & 0.4774 & 1.755 \\
\multicolumn{5}{@{}p{\linewidth}@{}}{\textbf{ECG $\to$ ABP; 3,478 groups, 500,544 waveforms}}\\*
51M & 0.8552 & 0.5294 & 0.8735 & 5.040 \\
117M & 0.8476 & 0.5143 & 0.8760 & 5.331 \\
\multicolumn{5}{@{}p{\linewidth}@{}}{\textbf{PPG $\to$ ABP; 3,478 groups, 500,544 waveforms}}\\*
51M & 0.8350 & 0.5002 & 0.8783 & 5.632 \\
117M & 0.8308 & 0.4964 & 0.8811 & 5.738 \\
\multicolumn{5}{@{}p{\linewidth}@{}}{\textbf{ECG + PPG $\to$ ABP; 3,478 groups, 500,544 waveforms}}\\*
51M & 0.7748 & 0.4374 & 0.9185 & 6.930 \\
117M & 0.7674 & 0.4279 & 0.9202 & 7.158 \\
\end{longtable}
\noindent{\footnotesize All values use a fixed pretrained checkpoint, zero task-specific adaptation steps and no new reconstruction heads. RMSE/MAE use normalized amplitude units; PCC is mean waveform correlation. Group identifiers are qualified by source dataset. Physical ABP errors are reported in the accompanying Excel workbook.\par}\medskip
\renewcommand{\theHtable}{S1.1}
\addtocounter{table}{-1}
\begin{longtable}{@{}>{\raggedright\arraybackslash}p{\dimexpr0.300000\linewidth-2\tabcolsep\relax}>{\raggedright\arraybackslash}p{\dimexpr0.080000\linewidth-2\tabcolsep\relax}>{\raggedright\arraybackslash}p{\dimexpr0.180000\linewidth-2\tabcolsep\relax}>{\raggedright\arraybackslash}p{\dimexpr0.180000\linewidth-2\tabcolsep\relax}>{\raggedright\arraybackslash}p{\dimexpr0.260000\linewidth-2\tabcolsep\relax}@{}}
\toprule
\multicolumn{5}{@{}p{\linewidth}@{}}{\textbf{B. ABP waveform error (mmHg)}}\\
Task & Scale & RMSE (mmHg) & MAE (mmHg) & MAE 95\% CI \\
\midrule\endfirsthead
\multicolumn{5}{@{}l}{\footnotesize Supplementary Table~\thetable\ (continued)}\\
\toprule
Task & Scale & RMSE (mmHg) & MAE (mmHg) & MAE 95\% CI \\
\midrule\endhead
\midrule\multicolumn{5}{r@{}}{\footnotesize Continued on next page}\\\endfoot
\bottomrule\endlastfoot
ECG $\to$ ABP & 51M & 21.380 & 13.236 & [13.099, 13.372] \\
PPG $\to$ ABP & 51M & 20.874 & 12.506 & [12.344, 12.667] \\
ECG + PPG $\to$ ABP & 51M & 19.370 & 10.935 & [10.808, 11.062] \\
ECG $\to$ ABP & 117M & 21.191 & 12.857 & [12.724, 12.990] \\
PPG $\to$ ABP & 117M & 20.770 & 12.410 & [12.252, 12.567] \\
ECG + PPG $\to$ ABP & 117M & 19.186 & 10.696 & [10.575, 10.818] \\
\end{longtable}
\noindent{\footnotesize Intervals are group-based 95\% confidence intervals.\par}
\renewcommand{\theHtable}{S1.2}
\addtocounter{table}{-1}
\begin{longtable}{@{}>{\raggedright\arraybackslash}p{\dimexpr0.360000\linewidth-2\tabcolsep\relax}>{\raggedright\arraybackslash}p{\dimexpr0.213333\linewidth-2\tabcolsep\relax}>{\raggedright\arraybackslash}p{\dimexpr0.213333\linewidth-2\tabcolsep\relax}>{\raggedright\arraybackslash}p{\dimexpr0.213333\linewidth-2\tabcolsep\relax}@{}}
\toprule
\multicolumn{4}{@{}p{\linewidth}@{}}{\textbf{C. Context and target definitions}}\\
Task & Observed context & Target & Relative sampling weight \\
\midrule\endfirsthead
\multicolumn{4}{@{}l}{\footnotesize Supplementary Table~\thetable\ (continued)}\\
\toprule
Task & Observed context & Target & Relative sampling weight \\
\midrule\endhead
\midrule\multicolumn{4}{r@{}}{\footnotesize Continued on next page}\\\endfoot
\bottomrule\endlastfoot
Random patches & Available non-target patches & 75\% of available channel-patches & 1 \\
Full channels & Available non-target channels & Up to 3 complete channels; at least 1 context & 1 \\
ECG to PPG & All available ECG & PPG & 2 \\
PPG to ECG & PPG & ECG lead II & 2 \\
ECG to ABP & All available ECG & ABP & 2 \\
PPG to ABP & PPG & ABP & 2 \\
ECG + PPG to ABP & All available ECG and PPG & ABP & 3 \\
\end{longtable}
\endgroup

\clearpage
\begingroup
\small
\setlength{\tabcolsep}{3pt}
\renewcommand{\arraystretch}{1.12}
\setlength{\LTleft}{0pt}
\setlength{\LTright}{0pt}
\setlength{\LTcapwidth}{\linewidth}
\renewcommand{\theHtable}{S2.0}
\begin{longtable}{@{}>{\raggedright\arraybackslash}p{\dimexpr0.300000\linewidth-2\tabcolsep\relax}>{\raggedright\arraybackslash}p{\dimexpr0.090000\linewidth-2\tabcolsep\relax}>{\raggedright\arraybackslash}p{\dimexpr0.180000\linewidth-2\tabcolsep\relax}>{\raggedright\arraybackslash}p{\dimexpr0.260000\linewidth-2\tabcolsep\relax}>{\raggedright\arraybackslash}p{\dimexpr0.170000\linewidth-2\tabcolsep\relax}@{}}
\caption{Effects of task-type and target-identity query interventions.}\label{tab:s2}\\
\toprule
\multicolumn{5}{@{}p{\linewidth}@{}}{\textbf{Relative RMSE effects}}\\
Task & Scale & RMSE increase (\%) & 95\% CI & Holm $P$ \\
\midrule\endfirsthead
\multicolumn{5}{@{}l}{\footnotesize Supplementary Table~\thetable\ (continued)}\\
\toprule
Task & Scale & RMSE increase (\%) & 95\% CI & Holm $P$ \\
\midrule\endhead
\midrule\multicolumn{5}{r@{}}{\footnotesize Continued on next page}\\\endfoot
\bottomrule\endlastfoot
\multicolumn{5}{@{}p{\linewidth}@{}}{\textbf{Task token removed}}\\*
Random-patch imputation & 51M & 15.0085 & [14.7813, 15.2357] & $<0.001$ \\
Full-channel reconstruction & 51M & 0.3105 & [0.2939, 0.3272] & $2.38\times10^{-296}$ \\
ECG $\to$ PPG & 51M & 0.4807 & [0.4436, 0.5177] & $4.21\times10^{-138}$ \\
PPG $\to$ ECG II & 51M & 0.3364 & [0.3114, 0.3614] & $1.30\times10^{-141}$ \\
ECG $\to$ ABP & 51M & 0.0162 & [-0.0340, 0.0664] & 1.0000 \\
PPG $\to$ ABP & 51M & 0.1284 & [0.0906, 0.1662] & $1.30\times10^{-10}$ \\
ECG + PPG $\to$ ABP & 51M & 0.0147 & [-0.0728, 0.1021] & 1.0000 \\
Random-patch imputation & 117M & 13.5346 & [13.3469, 13.7223] & $<0.001$ \\
Full-channel reconstruction & 117M & 0.2380 & [0.2242, 0.2517] & $1.40\times10^{-261}$ \\
ECG $\to$ PPG & 117M & 0.3345 & [0.3044, 0.3645] & $8.82\times10^{-106}$ \\
PPG $\to$ ECG II & 117M & 0.2172 & [0.2014, 0.2331] & $1.86\times10^{-144}$ \\
ECG $\to$ ABP & 117M & 0.1690 & [0.1211, 0.2168] & $1.80\times10^{-11}$ \\
PPG $\to$ ABP & 117M & 0.2834 & [0.2121, 0.3548] & $4.31\times10^{-14}$ \\
ECG + PPG $\to$ ABP & 117M & 0.0076 & [-0.0298, 0.0449] & 1.0000 \\
\multicolumn{5}{@{}p{\linewidth}@{}}{\textbf{Target identity mismatched}}\\*
Random-patch imputation & 51M & 85.9366 & [84.7027, 87.1706] & $<0.001$ \\
Full-channel reconstruction & 51M & 24.8989 & [24.3746, 25.4231] & $<0.001$ \\
ECG $\to$ PPG & 51M & 24.2777 & [23.6145, 24.9408] & $<0.001$ \\
PPG $\to$ ECG II & 51M & 2.5860 & [2.4299, 2.7421] & $9.52\times10^{-234}$ \\
ECG $\to$ ABP & 51M & 2.5753 & [2.4175, 2.7331] & $1.78\times10^{-221}$ \\
PPG $\to$ ABP & 51M & 3.1149 & [2.8605, 3.3694] & $1.64\times10^{-131}$ \\
ECG + PPG $\to$ ABP & 51M & 3.7230 & [3.5081, 3.9380] & $2.03\times10^{-260}$ \\
Random-patch imputation & 117M & 95.8409 & [94.5970, 97.0849] & $<0.001$ \\
Full-channel reconstruction & 117M & 23.8803 & [23.3466, 24.4140] & $<0.001$ \\
ECG $\to$ PPG & 117M & 9.5678 & [9.1862, 9.9494] & $<0.001$ \\
PPG $\to$ ECG II & 117M & 3.2210 & [3.0263, 3.4156] & $6.07\times10^{-234}$ \\
ECG $\to$ ABP & 117M & 3.6282 & [3.4037, 3.8527] & $1.94\times10^{-211}$ \\
PPG $\to$ ABP & 117M & 4.8943 & [4.5743, 5.2143] & $1.21\times10^{-198}$ \\
ECG + PPG $\to$ ABP & 117M & 4.8007 & [4.5308, 5.0705] & $1.06\times10^{-264}$ \\
\end{longtable}
\noindent{\footnotesize Relative change is $100(\mathrm{RMSE}_{\mathrm{intervened}}/\mathrm{RMSE}_{\mathrm{correct}}-1)$. Paired cluster delta-method intervals account for within-group covariance. Holm-adjusted $P$ values test absolute RMSE differences within the 56-comparison family (Supplementary Note~\ref{note:statistics}).\par}
\noindent{\footnotesize The accompanying source data provide absolute RMSE and PCC effects and equal-group sensitivity analyses.\par}
\endgroup

\clearpage
\begingroup
\small
\setlength{\tabcolsep}{3pt}
\renewcommand{\arraystretch}{1.12}
\setlength{\LTleft}{0pt}
\setlength{\LTright}{0pt}
\setlength{\LTcapwidth}{\linewidth}
\renewcommand{\theHtable}{S3.0}
\begin{longtable}{@{}>{\raggedright\arraybackslash}p{\dimexpr0.165000\linewidth-2\tabcolsep\relax}>{\raggedright\arraybackslash}p{\dimexpr0.160000\linewidth-2\tabcolsep\relax}>{\raggedright\arraybackslash}p{\dimexpr0.135000\linewidth-2\tabcolsep\relax}>{\raggedright\arraybackslash}p{\dimexpr0.240000\linewidth-2\tabcolsep\relax}>{\raggedright\arraybackslash}p{\dimexpr0.150000\linewidth-2\tabcolsep\relax}>{\raggedright\arraybackslash}p{\dimexpr0.150000\linewidth-2\tabcolsep\relax}@{}}
\caption{Patient-paired comparisons between adapted waveform models.}\label{tab:s3}\\
\toprule
\multicolumn{6}{@{}p{\linewidth}@{}}{\textbf{Equal-patient MSE comparisons}}\\
CardioQuery & Comparator & $\Delta$MSE & 95\% CI & Raw $P$ & Holm $P$ \\
\midrule\endfirsthead
\multicolumn{6}{@{}l}{\footnotesize Supplementary Table~\thetable\ (continued)}\\
\toprule
CardioQuery & Comparator & $\Delta$MSE & 95\% CI & Raw $P$ & Holm $P$ \\
\midrule\endhead
\midrule\multicolumn{6}{r@{}}{\footnotesize Continued on next page}\\\endfoot
\bottomrule\endlastfoot
\multicolumn{6}{@{}p{\linewidth}@{}}{\textbf{ECG $\to$ PPG}}\\*
CQ 51M & CSFM & -0.01218 & [-0.01696, -0.00789] & $5.00\times10^{-4}$ & 0.0090 \\
CQ 51M & U-Net & 0.00039 & [-0.00253, 0.00342] & 0.8066 & 1.0000 \\
CQ 51M & UniCardio (adapted) & -0.04946 & [-0.05427, -0.04473] & $5.00\times10^{-4}$ & 0.0090 \\
CQ 117M & CSFM & -0.01349 & [-0.01872, -0.00892] & $5.00\times10^{-4}$ & 0.0090 \\
CQ 117M & U-Net & -0.00092 & [-0.00431, 0.00256] & 0.6037 & 1.0000 \\
CQ 117M & UniCardio (adapted) & -0.05077 & [-0.05529, -0.04643] & $5.00\times10^{-4}$ & 0.0090 \\
\multicolumn{6}{@{}p{\linewidth}@{}}{\textbf{PPG $\to$ ECG II}}\\*
CQ 51M & CSFM & 0.00136 & [-0.00373, 0.00662] & 0.6187 & 1.0000 \\
CQ 51M & U-Net & 0.01512 & [0.01040, 0.01997] & $5.00\times10^{-4}$ & 0.0090 \\
CQ 51M & UniCardio (adapted) & -0.08315 & [-0.08951, -0.07670] & $5.00\times10^{-4}$ & 0.0090 \\
CQ 117M & CSFM & -0.00107 & [-0.00577, 0.00389] & 0.6807 & 1.0000 \\
CQ 117M & U-Net & 0.01269 & [0.00895, 0.01675] & $5.00\times10^{-4}$ & 0.0090 \\
CQ 117M & UniCardio (adapted) & -0.08558 & [-0.09181, -0.07931] & $5.00\times10^{-4}$ & 0.0090 \\
\multicolumn{6}{@{}p{\linewidth}@{}}{\textbf{ECG + PPG $\to$ ABP}}\\*
CQ 51M & CSFM & -8.90933 & [-16.68188, -1.49859] & 0.0205 & 0.1229 \\
CQ 51M & U-Net & -15.46700 & [-23.20325, -7.80557] & 0.0015 & 0.0120 \\
CQ 51M & UniCardio (adapted) & -26.77307 & [-35.22165, -18.88572] & $5.00\times10^{-4}$ & 0.0090 \\
CQ 117M & CSFM & -4.75788 & [-11.70431, 2.38065] & 0.1794 & 0.8971 \\
CQ 117M & U-Net & -11.31555 & [-18.17881, -4.56409] & 0.0025 & 0.0175 \\
CQ 117M & UniCardio (adapted) & -22.62161 & [-32.28740, -12.98663] & $5.00\times10^{-4}$ & 0.0090 \\
\end{longtable}
\noindent{\footnotesize Effects are CardioQuery minus comparator; negative values favour CardioQuery. Window MSE is first averaged within patient and then across three downstream fits, with equal patient weights. Units are mmHg$^2$ for ABP and normalized amplitude squared otherwise. Unadjusted percentile intervals use 2,000 paired-patient bootstrap draws. Two-sided centred-bootstrap null approximations retain the original 18-comparison Holm family. Sample sizes are 258 patients/3,100 windows for ABP and 469 patients/7,664 windows per translation task.\par}\medskip
\noindent{\footnotesize Supplementary Note~\ref{note:statistics} specifies the patient-weighted tests and the separate window-weighted contrasts used in Fig.~\ref{fig:cardioquery-r2}.\par}
\endgroup

\clearpage
\begingroup
\small
\setlength{\tabcolsep}{3pt}
\renewcommand{\arraystretch}{1.12}
\setlength{\LTleft}{0pt}
\setlength{\LTright}{0pt}
\setlength{\LTcapwidth}{\linewidth}
\renewcommand{\theHtable}{S4.0}
\begin{longtable}{@{}>{\raggedright\arraybackslash}p{\dimexpr0.250000\linewidth-2\tabcolsep\relax}>{\raggedright\arraybackslash}p{\dimexpr0.130000\linewidth-2\tabcolsep\relax}>{\raggedright\arraybackslash}p{\dimexpr0.100000\linewidth-2\tabcolsep\relax}>{\raggedright\arraybackslash}p{\dimexpr0.140000\linewidth-2\tabcolsep\relax}>{\raggedright\arraybackslash}p{\dimexpr0.230000\linewidth-2\tabcolsep\relax}>{\raggedright\arraybackslash}p{\dimexpr0.150000\linewidth-2\tabcolsep\relax}@{}}
\caption{Task-adaptation gains and patient calibration.}\label{tab:s4}\\
\toprule
\multicolumn{6}{@{}p{\linewidth}@{}}{\textbf{A. Direct minus adapted patient error}}\\
Task & Model & Metric & Reduction & 95\% CI / fraction & Holm $P$ \\
\midrule\endfirsthead
\multicolumn{6}{@{}l}{\footnotesize Supplementary Table~\thetable\ (continued)}\\
\toprule
Task & Model & Metric & Reduction & 95\% CI / fraction & Holm $P$ \\
\midrule\endhead
\midrule\multicolumn{6}{r@{}}{\footnotesize Continued on next page}\\\endfoot
\bottomrule\endlastfoot
ECG $\to$ PPG & CQ 51M & MSE & 0.19374 & [0.18253, 0.20466] & $3.00\times10^{-4}$ \\
PPG $\to$ ECG II & CQ 51M & MSE & 0.40942 & [0.38949, 0.42948] & $3.00\times10^{-4}$ \\
ECG + PPG $\to$ ABP & CQ 51M & MSE & 22.72031 & [12.71176, 33.25025] & $3.00\times10^{-4}$ \\
ECG $\to$ PPG & CQ 117M & MSE & 0.21596 & [0.20444, 0.22745] & $3.00\times10^{-4}$ \\
PPG $\to$ ECG II & CQ 117M & MSE & 0.45626 & [0.43600, 0.47643] & $3.00\times10^{-4}$ \\
ECG + PPG $\to$ ABP & CQ 117M & MSE & 13.83412 & [1.49876, 27.55653] & 0.0308 \\
\multicolumn{6}{@{}p{\linewidth}@{}}{\textbf{RMSE reductions used in Figure 2d}}\\*
ECG $\to$ PPG & CQ 51M & RMSE & 0.14559 & [0.13813, 0.15296] & $3.00\times10^{-4}$ \\
ECG $\to$ PPG & CQ 117M & RMSE & 0.15909 & [0.15129, 0.16706] & $3.00\times10^{-4}$ \\
ECG + PPG $\to$ ABP & CQ 51M & RMSE & 0.72218 & [0.46662, 0.98185] & $3.00\times10^{-4}$ \\
ECG + PPG $\to$ ABP & CQ 117M & RMSE & 0.40811 & [0.11041, 0.70783] & 0.0071 \\
PPG $\to$ ECG II & CQ 51M & RMSE & 0.20794 & [0.19850, 0.21743] & $3.00\times10^{-4}$ \\
PPG $\to$ ECG II & CQ 117M & RMSE & 0.22987 & [0.22020, 0.23946] & $3.00\times10^{-4}$ \\
\end{longtable}
\noindent{\footnotesize Reduction is Direct minus the mean of three own-model adapted fits, calculated within each patient and then averaged equally across patients. MSE and RMSE are separate estimands. ABP units are mmHg$^2$ and mmHg, respectively; other amplitude units are normalized. Intervals use 20,000 paired-patient bootstrap draws. Two-sided 20,000-draw patient sign-flip tests use a separate six-comparison Holm family for each metric. All 2,392 patient/model/task observations enter the RMSE analysis.\par}\medskip
\renewcommand{\theHtable}{S4.1}
\addtocounter{table}{-1}
\begin{longtable}{@{}>{\raggedright\arraybackslash}p{\dimexpr0.210000\linewidth-2\tabcolsep\relax}>{\raggedright\arraybackslash}p{\dimexpr0.150000\linewidth-2\tabcolsep\relax}>{\raggedright\arraybackslash}p{\dimexpr0.210000\linewidth-2\tabcolsep\relax}>{\raggedright\arraybackslash}p{\dimexpr0.150000\linewidth-2\tabcolsep\relax}>{\raggedright\arraybackslash}p{\dimexpr0.280000\linewidth-2\tabcolsep\relax}@{}}
\toprule
\multicolumn{5}{@{}p{\linewidth}@{}}{\textbf{B. Patient calibration of continuous ABP}}\\
Model & Before MAE & After MAE & MAE reduction & Reduction 95\% CI \\
\midrule\endfirsthead
\multicolumn{5}{@{}l}{\footnotesize Supplementary Table~\thetable\ (continued)}\\
\toprule
Model & Before MAE & After MAE & MAE reduction & Reduction 95\% CI \\
\midrule\endhead
\midrule\multicolumn{5}{r@{}}{\footnotesize Continued on next page}\\\endfoot
\bottomrule\endlastfoot
CQ 51M & 11.240 & $10.785\pm0.156$ & 0.455 & [0.136, 0.783] \\
CQ 117M & 11.417 & $10.883\pm0.119$ & 0.534 & [-0.043, 1.111] \\
CSFM & 11.378 & $10.652\pm0.298$ & 0.726 & [0.234, 1.222] \\
\end{longtable}
\noindent{\footnotesize Errors are in mmHg. The separate calibration evaluation contains 516 disjoint test windows from the same 258 patients. Each model starts from its task-adapted seed-42 checkpoint; three calibration fits update model weights. After-calibration values show mean $\pm$ sample SD across these fits. Before-calibration values use one checkpoint. Reduction is before minus after; intervals use 20,000 paired-patient bootstrap draws. The endpoint is continuous ABP waveform MAE.\par}\medskip
\endgroup

\clearpage
\begingroup
\small
\setlength{\tabcolsep}{3pt}
\renewcommand{\arraystretch}{1.12}
\setlength{\LTleft}{0pt}
\setlength{\LTright}{0pt}
\setlength{\LTcapwidth}{\linewidth}
\renewcommand{\theHtable}{S5.0}
\begin{longtable}{@{}>{\raggedright\arraybackslash}p{\dimexpr0.300000\linewidth-2\tabcolsep\relax}>{\raggedright\arraybackslash}p{\dimexpr0.080000\linewidth-2\tabcolsep\relax}>{\raggedright\arraybackslash}p{\dimexpr0.155000\linewidth-2\tabcolsep\relax}>{\raggedright\arraybackslash}p{\dimexpr0.155000\linewidth-2\tabcolsep\relax}>{\raggedright\arraybackslash}p{\dimexpr0.155000\linewidth-2\tabcolsep\relax}>{\raggedright\arraybackslash}p{\dimexpr0.155000\linewidth-2\tabcolsep\relax}@{}}
\caption{Inference-time temporal-bias responses and paired endpoint tests.}\label{tab:s5}\\
\toprule
\multicolumn{6}{@{}p{\linewidth}@{}}{\textbf{A. RMSE across bias strengths}}\\
Task & Scale & $\alpha=0$ & $\alpha=0.25$ & $\alpha=0.5$ & $\alpha=1$ \\
\midrule\endfirsthead
\multicolumn{6}{@{}l}{\footnotesize Supplementary Table~\thetable\ (continued)}\\
\toprule
Task & Scale & $\alpha=0$ & $\alpha=0.25$ & $\alpha=0.5$ & $\alpha=1$ \\
\midrule\endhead
\midrule\multicolumn{6}{r@{}}{\footnotesize Continued on next page}\\\endfoot
\bottomrule\endlastfoot
Random-patch imputation & 51M & 0.781276 & 0.780362 & 0.780106 & 0.779830 \\
Random-patch imputation & 117M & 0.779693 & 0.779270 & 0.779096 & 0.778926 \\
Full-channel reconstruction & 51M & 1.095767 & 1.094861 & 1.094862 & 1.094974 \\
Full-channel reconstruction & 117M & 1.091935 & 1.091369 & 1.091234 & 1.091129 \\
ECG $\to$ PPG & 51M & 0.775320 & 0.772071 & 0.771926 & 0.772037 \\
ECG $\to$ PPG & 117M & 0.770023 & 0.768938 & 0.768784 & 0.768689 \\
PPG $\to$ ECG II & 51M & 1.580735 & 1.581228 & 1.581398 & 1.581559 \\
PPG $\to$ ECG II & 117M & 1.575405 & 1.575115 & 1.575014 & 1.574940 \\
ECG $\to$ ABP & 51M & 0.857490 & 0.855594 & 0.855305 & 0.855185 \\
ECG $\to$ ABP & 117M & 0.848489 & 0.847895 & 0.847742 & 0.847639 \\
PPG $\to$ ABP & 51M & 0.837268 & 0.835667 & 0.835275 & 0.834965 \\
PPG $\to$ ABP & 117M & 0.831819 & 0.831159 & 0.830961 & 0.830807 \\
ECG + PPG $\to$ ABP & 51M & 0.776978 & 0.775252 & 0.774954 & 0.774812 \\
ECG + PPG $\to$ ABP & 117M & 0.768189 & 0.767673 & 0.767523 & 0.767428 \\
\end{longtable}
\renewcommand{\theHtable}{S5.1}
\addtocounter{table}{-1}
\begin{longtable}{@{}>{\raggedright\arraybackslash}p{\dimexpr0.240000\linewidth-2\tabcolsep\relax}>{\raggedright\arraybackslash}p{\dimexpr0.080000\linewidth-2\tabcolsep\relax}>{\raggedright\arraybackslash}p{\dimexpr0.100000\linewidth-2\tabcolsep\relax}>{\raggedright\arraybackslash}p{\dimexpr0.170000\linewidth-2\tabcolsep\relax}>{\raggedright\arraybackslash}p{\dimexpr0.250000\linewidth-2\tabcolsep\relax}>{\raggedright\arraybackslash}p{\dimexpr0.160000\linewidth-2\tabcolsep\relax}@{}}
\toprule
\multicolumn{6}{@{}p{\linewidth}@{}}{\textbf{B. Full-strength versus disabled bias}}\\
Task & Scale & Metric & Improvement & 95\% CI & Holm $P$ \\
\midrule\endfirsthead
\multicolumn{6}{@{}l}{\footnotesize Supplementary Table~\thetable\ (continued)}\\
\toprule
Task & Scale & Metric & Improvement & 95\% CI & Holm $P$ \\
\midrule\endhead
\midrule\multicolumn{6}{r@{}}{\footnotesize Continued on next page}\\\endfoot
\bottomrule\endlastfoot
Random-patch imputation & 51M & PCC & 0.0012082 & [0.0011706, 0.0012458] & $<0.001$ \\
Random-patch imputation & 51M & RMSE & 0.0014464 & [0.0013853, 0.0015076] & $<0.001$ \\
Full-channel reconstruction & 51M & PCC & 0.0011934 & [0.0011043, 0.0012825] & $9.45\times10^{-150}$ \\
Full-channel reconstruction & 51M & RMSE & 0.0007931 & [0.0006108, 0.0009754] & $1.06\times10^{-16}$ \\
ECG $\to$ PPG & 51M & PCC & 0.0030398 & [0.0028791, 0.0032006] & $2.67\times10^{-273}$ \\
ECG $\to$ PPG & 51M & RMSE & 0.0032825 & [0.0028933, 0.0036718] & $3.60\times10^{-59}$ \\
PPG $\to$ ECG II & 51M & PCC & -0.0002238 & [-0.0003627, -0.0000849] & 0.0016 \\
PPG $\to$ ECG II & 51M & RMSE & -0.0008239 & [-0.0010324, -0.0006154] & $4.32\times10^{-14}$ \\
ECG $\to$ ABP & 51M & PCC & 0.0025555 & [0.0023300, 0.0027810] & $3.54\times10^{-101}$ \\
ECG $\to$ ABP & 51M & RMSE & 0.0023049 & [0.0017966, 0.0028131] & $7.60\times10^{-18}$ \\
PPG $\to$ ABP & 51M & PCC & 0.0012590 & [0.0011474, 0.0013706] & $2.70\times10^{-100}$ \\
PPG $\to$ ABP & 51M & RMSE & 0.0023029 & [0.0018566, 0.0027492] & $8.85\times10^{-23}$ \\
ECG + PPG $\to$ ABP & 51M & PCC & 0.0013256 & [0.0012222, 0.0014289] & $3.93\times10^{-127}$ \\
ECG + PPG $\to$ ABP & 51M & RMSE & 0.0021658 & [0.0017492, 0.0025825] & $4.70\times10^{-23}$ \\
Random-patch imputation & 117M & PCC & 0.0004595 & [0.0004428, 0.0004762] & $<0.001$ \\
Random-patch imputation & 117M & RMSE & 0.0007668 & [0.0007294, 0.0008043] & $<0.001$ \\
Full-channel reconstruction & 117M & PCC & 0.0009850 & [0.0009295, 0.0010406] & $7.71\times10^{-261}$ \\
Full-channel reconstruction & 117M & RMSE & 0.0008056 & [0.0007231, 0.0008880] & $2.63\times10^{-80}$ \\
ECG $\to$ PPG & 117M & PCC & 0.0019275 & [0.0018103, 0.0020447] & $2.98\times10^{-211}$ \\
ECG $\to$ PPG & 117M & RMSE & 0.0013345 & [0.0012001, 0.0014688] & $4.44\times10^{-81}$ \\
PPG $\to$ ECG II & 117M & PCC & 0.0006462 & [0.0005315, 0.0007609] & $4.33\times10^{-27}$ \\
PPG $\to$ ECG II & 117M & RMSE & 0.0004655 & [0.0003053, 0.0006258] & $2.57\times10^{-8}$ \\
ECG $\to$ ABP & 117M & PCC & 0.0011556 & [0.0010212, 0.0012900] & $2.84\times10^{-60}$ \\
ECG $\to$ ABP & 117M & RMSE & 0.0008499 & [0.0006250, 0.0010747] & $4.70\times10^{-13}$ \\
PPG $\to$ ABP & 117M & PCC & 0.0009139 & [0.0008546, 0.0009732] & $6.14\times10^{-177}$ \\
PPG $\to$ ABP & 117M & RMSE & 0.0010120 & [0.0007648, 0.0012591] & $6.70\times10^{-15}$ \\
ECG + PPG $\to$ ABP & 117M & PCC & 0.0005349 & [0.0004885, 0.0005813] & $2.44\times10^{-104}$ \\
ECG + PPG $\to$ ABP & 117M & RMSE & 0.0007612 & [0.0005820, 0.0009405] & $7.19\times10^{-16}$ \\
\end{longtable}
\noindent{\footnotesize Improvement is $\mathrm{RMSE}(0)-\mathrm{RMSE}(1)$ for RMSE and $\mathrm{PCC}(1)-\mathrm{PCC}(0)$ for PCC. Negative values indicate poorer performance at full strength. Intervals are waveform-weighted, cluster-robust 95\% delta-method $t$ intervals. Tests are two-sided with Holm adjustment across 28 comparisons.\par}
\noindent{\footnotesize The source data include PCC trajectories and group-balanced sensitivity estimates. The latter use the full-strength minus disabled-bias difference for both metrics.\par}
\endgroup

\clearpage
\begingroup
\small
\setlength{\tabcolsep}{3pt}
\renewcommand{\arraystretch}{1.12}
\setlength{\LTleft}{0pt}
\setlength{\LTright}{0pt}
\setlength{\LTcapwidth}{\linewidth}
\renewcommand{\theHtable}{S6.0}
\begin{longtable}{@{}>{\raggedright\arraybackslash}p{\dimexpr0.226000\linewidth-2\tabcolsep\relax}>{\raggedright\arraybackslash}p{\dimexpr0.084000\linewidth-2\tabcolsep\relax}>{\raggedright\arraybackslash}p{\dimexpr0.115000\linewidth-2\tabcolsep\relax}>{\raggedright\arraybackslash}p{\dimexpr0.115000\linewidth-2\tabcolsep\relax}>{\raggedright\arraybackslash}p{\dimexpr0.115000\linewidth-2\tabcolsep\relax}>{\raggedright\arraybackslash}p{\dimexpr0.115000\linewidth-2\tabcolsep\relax}>{\raggedright\arraybackslash}p{\dimexpr0.115000\linewidth-2\tabcolsep\relax}>{\raggedright\arraybackslash}p{\dimexpr0.115000\linewidth-2\tabcolsep\relax}@{}}
\caption{Retrained architectural ablations and model configurations.}\label{tab:s6}\\
\toprule
\multicolumn{8}{@{}p{\linewidth}@{}}{\textbf{A. Full, No-lag and Linear-stem checkpoints}}\\
Task & Scale & Full RMSE & No-lag RMSE & Linear RMSE & Full PCC & No-lag PCC & Linear PCC \\
\midrule\endfirsthead
\multicolumn{8}{@{}l}{\footnotesize Supplementary Table~\thetable\ (continued)}\\
\toprule
Task & Scale & Full RMSE & No-lag RMSE & Linear RMSE & Full PCC & No-lag PCC & Linear PCC \\
\midrule\endhead
\midrule\multicolumn{8}{r@{}}{\footnotesize Continued on next page}\\\endfoot
\bottomrule\endlastfoot
Random-patch imputation & 51M & 0.77983 & 0.79563 & 0.79041 & 0.86013 & 0.85407 & 0.85580 \\
Random-patch imputation & 117M & 0.77893 & 0.79466 & 0.77971 & 0.86046 & 0.85312 & 0.86046 \\
Full-channel reconstruction & 51M & 1.09497 & 1.09640 & 1.09818 & 0.72753 & 0.72708 & 0.72562 \\
Full-channel reconstruction & 117M & 1.09113 & 1.09289 & 1.09271 & 0.73073 & 0.72848 & 0.72899 \\
ECG $\to$ PPG & 51M & 0.77204 & 0.77252 & 0.77165 & 0.77590 & 0.77597 & 0.77667 \\
ECG $\to$ PPG & 117M & 0.76869 & 0.76937 & 0.76813 & 0.77807 & 0.77733 & 0.77874 \\
PPG $\to$ ECG II & 51M & 1.58156 & 1.58183 & 1.58405 & 0.47016 & 0.46942 & 0.46665 \\
PPG $\to$ ECG II & 117M & 1.57494 & 1.57728 & 1.57862 & 0.47737 & 0.47311 & 0.47238 \\
ECG $\to$ ABP & 51M & 0.85519 & 0.85479 & 0.85976 & 0.87355 & 0.87350 & 0.87315 \\
ECG $\to$ ABP & 117M & 0.84764 & 0.84972 & 0.84981 & 0.87599 & 0.87544 & 0.87636 \\
PPG $\to$ ABP & 51M & 0.83496 & 0.83725 & 0.83654 & 0.87834 & 0.87783 & 0.87604 \\
PPG $\to$ ABP & 117M & 0.83081 & 0.83419 & 0.83470 & 0.88109 & 0.87831 & 0.87882 \\
ECG + PPG $\to$ ABP & 51M & 0.77481 & 0.77380 & 0.78008 & 0.91848 & 0.91887 & 0.91669 \\
ECG + PPG $\to$ ABP & 117M & 0.76743 & 0.77078 & 0.77074 & 0.92018 & 0.91940 & 0.91962 \\
\end{longtable}
\renewcommand{\theHtable}{S6.1}
\addtocounter{table}{-1}
\begin{longtable}{@{}>{\raggedright\arraybackslash}p{\dimexpr0.360000\linewidth-2\tabcolsep\relax}>{\raggedright\arraybackslash}p{\dimexpr0.213333\linewidth-2\tabcolsep\relax}>{\raggedright\arraybackslash}p{\dimexpr0.213333\linewidth-2\tabcolsep\relax}>{\raggedright\arraybackslash}p{\dimexpr0.213333\linewidth-2\tabcolsep\relax}@{}}
\toprule
\multicolumn{4}{@{}p{\linewidth}@{}}{\textbf{B. Architecture and checkpoint configurations}}\\
Setting & 3.02M & 51M & 117M \\
\midrule\endfirsthead
\multicolumn{4}{@{}l}{\footnotesize Supplementary Table~\thetable\ (continued)}\\
\toprule
Setting & 3.02M & 51M & 117M \\
\midrule\endhead
\midrule\multicolumn{4}{r@{}}{\footnotesize Continued on next page}\\\endfoot
\bottomrule\endlastfoot
Encoder / decoder width & 192 & 768 & 768 \\
Encoder layers & 6 & 6 & 12 \\
Decoder layers & 2 & 3 & 2 \\
Encoder / decoder heads & 6 & 8 & 12 \\
Feedforward width & 384 & 1024 & 3072 \\
Stem width per branch & 4 & 33 & 53 \\
Patch samples & 25 & 25 & 25 \\
Attention / embedding dropout & 0.1 & 0.1 & 0.1 \\
Pooling & Visible-token mean & Visible-token mean & Visible-token mean \\
Parameters & Approximately 3.02M & 51,074,312 & 117,088,600 \\
No-lag parameters & Not used here & 51,074,056 & 117,088,216 \\
Linear-stem parameters & Not used here & 43,546,724 & 104,952,292 \\
Principal / cost checkpoint training & Cost checkpoint epoch 49 & 100 sampled epochs & 100 sampled epochs \\
\end{longtable}
\noindent{\footnotesize RMSE is reported in normalized waveform units. Paired tests across the two ablations use a 56-comparison Holm family (Supplementary Note~\ref{note:statistics}).\par}
\endgroup

\clearpage
\begingroup
\small
\setlength{\tabcolsep}{3pt}
\renewcommand{\arraystretch}{1.12}
\setlength{\LTleft}{0pt}
\setlength{\LTright}{0pt}
\setlength{\LTcapwidth}{\linewidth}
\renewcommand{\theHtable}{S7.0}
\begin{longtable}{@{}>{\raggedright\arraybackslash}p{\dimexpr0.340000\linewidth-2\tabcolsep\relax}>{\raggedright\arraybackslash}p{\dimexpr0.220000\linewidth-2\tabcolsep\relax}>{\raggedright\arraybackslash}p{\dimexpr0.220000\linewidth-2\tabcolsep\relax}>{\raggedright\arraybackslash}p{\dimexpr0.220000\linewidth-2\tabcolsep\relax}@{}}
\caption{Diagnostic transfer and patient-paired tests.}\label{tab:s7}\\
\toprule
\multicolumn{4}{@{}p{\linewidth}@{}}{\textbf{A. Six-limb diagnostic transfer}}\\
Model & Macro AUROC & Macro AUPRC & ECE \\
\midrule\endfirsthead
\multicolumn{4}{@{}l}{\footnotesize Supplementary Table~\thetable\ (continued)}\\
\toprule
Model & Macro AUROC & Macro AUPRC & ECE \\
\midrule\endhead
\midrule\multicolumn{4}{r@{}}{\footnotesize Continued on next page}\\\endfoot
\bottomrule\endlastfoot
\multicolumn{4}{@{}p{\linewidth}@{}}{\textbf{PTB-XL; Six-limb}}\\*
CQ 51M & $0.8821\pm0.0001$ & $0.7202\pm0.0005$ & $0.1144\pm0.0005$ \\
CQ 117M & $0.8827\pm0.0015$ & $0.7215\pm0.0025$ & $0.1159\pm0.0056$ \\
CSFM & $0.8713\pm0.0004$ & $0.6978\pm0.0009$ & $0.1157\pm0.0004$ \\
ECGFounder & $0.8768\pm0.0003$ & $0.7163\pm0.0001$ & $0.1601\pm0.0026$ \\
ResNet & $0.8805\pm0.0016$ & $0.7229\pm0.0028$ & $0.1178\pm0.0209$ \\
\multicolumn{4}{@{}p{\linewidth}@{}}{\textbf{Chapman; Six-limb}}\\*
CQ 3M & $0.9002\pm0.0004$ & $0.3025\pm0.0011$ & $0.2123\pm0.0051$ \\
CQ 51M & $0.9164\pm0.0001$ & $0.3556\pm0.0012$ & $0.2716\pm0.0035$ \\
CQ 117M & $0.9214\pm0.0010$ & $0.3744\pm0.0035$ & $0.2104\pm0.0471$ \\
CSFM & $0.9171\pm0.0004$ & $0.3809\pm0.0013$ & $0.3269\pm0.0069$ \\
ECGFounder & $0.9182\pm0.0015$ & $0.4188\pm0.0050$ & $0.3574\pm0.0177$ \\
ResNet & $0.9218\pm0.0023$ & $0.3812\pm0.0069$ & $0.1198\pm0.0231$ \\
\end{longtable}
\noindent{\footnotesize Values are means $\pm$ sample SD across three downstream fits. PTB-XL uses the same 2,158 records from 1,877 patients for all five models, including aligned ECGFounder probabilities. The Chapman cohort and ECE definition are specified in Extended Data Table~\ref{tab:r4_diagnosis}. ECGFounder results from its original 2,198-record PTB-XL export are retained separately in the accompanying Excel workbook.\par}\medskip

\renewcommand{\theHtable}{S7.1}
\addtocounter{table}{-1}
\begin{longtable}{@{}>{\raggedright\arraybackslash}p{\dimexpr0.270000\linewidth-2\tabcolsep\relax}>{\raggedright\arraybackslash}p{\dimexpr0.115000\linewidth-2\tabcolsep\relax}>{\raggedright\arraybackslash}p{\dimexpr0.170000\linewidth-2\tabcolsep\relax}>{\raggedright\arraybackslash}p{\dimexpr0.220000\linewidth-2\tabcolsep\relax}>{\raggedright\arraybackslash}p{\dimexpr0.105000\linewidth-2\tabcolsep\relax}>{\raggedright\arraybackslash}p{\dimexpr0.120000\linewidth-2\tabcolsep\relax}@{}}
\toprule
\multicolumn{6}{@{}p{\linewidth}@{}}{\textbf{B. Patient-paired PTB-XL diagnosis comparisons}}\\
Comparison & Metric & Improvement & 95\% CI & Groups & Holm $P$ \\
\midrule\endfirsthead
\multicolumn{6}{@{}l}{\footnotesize Supplementary Table~\thetable\ (continued)}\\
\toprule
Comparison & Metric & Improvement & 95\% CI & Groups & Holm $P$ \\
\midrule\endhead
\midrule\multicolumn{6}{r@{}}{\footnotesize Continued on next page}\\\endfoot
\bottomrule\endlastfoot
\multicolumn{6}{@{}p{\linewidth}@{}}{\textbf{PTB-XL diagnosis}}\\*
CQ 51M; I--II\newline vs. CSFM; I--II & AUROC & 0.01458 & [0.00767, 0.02100] & 1,877 & 0.0140 \\
CQ 117M; I--II\newline vs. CSFM; I--II & AUROC & 0.01512 & [0.00874, 0.02123] & 1,877 & 0.0140 \\
CQ 51M; Six-limb\newline vs. CSFM; Six-limb & AUROC & 0.01118 & [0.00482, 0.01711] & 1,877 & 0.0225 \\
CQ 117M; Six-limb\newline vs. CSFM; Six-limb & AUROC & 0.01194 & [0.00596, 0.01777] & 1,877 & 0.0140 \\
CQ 51M; 12-lead\newline vs. CSFM; 12-lead & AUROC & 0.01289 & [0.00694, 0.01831] & 1,877 & 0.0140 \\
CQ 117M; 12-lead\newline vs. CSFM; 12-lead & AUROC & 0.01304 & [0.00693, 0.01866] & 1,877 & 0.0140 \\
\end{longtable}
\noindent{\footnotesize Positive differences indicate higher AUROC for CardioQuery than for Official CSFM Base. Intervals are unadjusted paired patient-bootstrap percentile intervals. Two-sided tests retain the original 28-comparison clinical Holm adjustment (Supplementary Note~\ref{note:statistics}).\par}
\endgroup

\clearpage
\begingroup
\small
\setlength{\tabcolsep}{3pt}
\renewcommand{\arraystretch}{1.12}
\setlength{\LTleft}{0pt}
\setlength{\LTright}{0pt}
\setlength{\LTcapwidth}{\linewidth}
\renewcommand{\theHtable}{S8.0}
\begin{longtable}{@{}>{\raggedright\arraybackslash}p{\dimexpr0.280000\linewidth-2\tabcolsep\relax}>{\raggedright\arraybackslash}p{\dimexpr0.180000\linewidth-2\tabcolsep\relax}>{\raggedright\arraybackslash}p{\dimexpr0.180000\linewidth-2\tabcolsep\relax}>{\raggedright\arraybackslash}p{\dimexpr0.180000\linewidth-2\tabcolsep\relax}>{\raggedright\arraybackslash}p{\dimexpr0.180000\linewidth-2\tabcolsep\relax}@{}}
\caption{Diagnostic utility of reconstructed waveforms and degraded inputs.}\label{tab:s8}\label{tab:r4_retention_utility}\\
\toprule
\multicolumn{5}{@{}p{\linewidth}@{}}{\textbf{All reconstruction and input conditions}}\\
Model & AUROC & AUPRC & ECE & F1 \\
\midrule\endfirsthead
\multicolumn{5}{@{}l}{\footnotesize Supplementary Table~\thetable\ (continued)}\\
\toprule
Model & AUROC & AUPRC & ECE & F1 \\
\midrule\endhead
\midrule\multicolumn{5}{r@{}}{\footnotesize Continued on next page}\\\endfoot
\bottomrule\endlastfoot
\multicolumn{5}{@{}p{\linewidth}@{}}{\textbf{Fixed classifier}}\\*
CSFM & $0.8670\pm0.0026$ & $0.7081\pm0.0031$ & $0.1125\pm0.0088$ & $0.6563\pm0.0074$ \\
CQ 51M & $0.8690\pm0.0033$ & $0.7080\pm0.0041$ & $0.1096\pm0.0068$ & $0.6586\pm0.0028$ \\
CQ 117M & $0.8701\pm0.0039$ & $0.7122\pm0.0055$ & $0.1135\pm0.0045$ & $0.6594\pm0.0043$ \\
U-Net & $0.8707\pm0.0027$ & $0.7115\pm0.0050$ & $0.1070\pm0.0058$ & $0.6585\pm0.0031$ \\
\multicolumn{5}{@{}p{\linewidth}@{}}{\textbf{Adapted classifier}}\\*
CSFM & $0.8731\pm0.0021$ & $0.7146\pm0.0048$ & $0.1012\pm0.0016$ & $0.6646\pm0.0019$ \\
CQ 51M & $0.8781\pm0.0014$ & $0.7176\pm0.0045$ & $0.1302\pm0.0159$ & $0.6620\pm0.0052$ \\
CQ 117M & $0.8780\pm0.0019$ & $0.7193\pm0.0017$ & $0.1191\pm0.0065$ & $0.6639\pm0.0034$ \\
U-Net & $0.8811\pm0.0006$ & $0.7239\pm0.0008$ & $0.1255\pm0.0142$ & $0.6659\pm0.0069$ \\
\multicolumn{5}{@{}p{\linewidth}@{}}{\textbf{20-dB noise}}\\*
CSFM & $0.8571\pm0.0058$ & $0.6900\pm0.0053$ & $0.1165\pm0.0126$ & $0.6399\pm0.0046$ \\
CQ 51M & $0.8669\pm0.0025$ & $0.7074\pm0.0034$ & $0.1017\pm0.0055$ & $0.6532\pm0.0021$ \\
CQ 117M & $0.8677\pm0.0025$ & $0.7116\pm0.0045$ & $0.1070\pm0.0031$ & $0.6549\pm0.0080$ \\
U-Net & $0.8673\pm0.0017$ & $0.7098\pm0.0033$ & $0.1010\pm0.0039$ & $0.6553\pm0.0068$ \\
\multicolumn{5}{@{}p{\linewidth}@{}}{\textbf{10-dB noise}}\\*
CSFM & $0.8350\pm0.0085$ & $0.6463\pm0.0113$ & $0.1074\pm0.0088$ & $0.5714\pm0.0036$ \\
CQ 51M & $0.8619\pm0.0031$ & $0.6968\pm0.0021$ & $0.0921\pm0.0028$ & $0.6293\pm0.0010$ \\
CQ 117M & $0.8625\pm0.0026$ & $0.7027\pm0.0055$ & $0.0987\pm0.0026$ & $0.6427\pm0.0113$ \\
U-Net & $0.8612\pm0.0022$ & $0.6949\pm0.0007$ & $0.0944\pm0.0062$ & $0.6191\pm0.0031$ \\
\multicolumn{5}{@{}p{\linewidth}@{}}{\textbf{II only}}\\*
CSFM & $0.7521\pm0.0284$ & $0.5248\pm0.0445$ & $0.2518\pm0.0690$ & $0.4281\pm0.0670$ \\
CQ 51M & $0.7808\pm0.0086$ & $0.5626\pm0.0077$ & $0.2132\pm0.0070$ & $0.5368\pm0.0303$ \\
CQ 117M & $0.7811\pm0.0233$ & $0.5746\pm0.0295$ & $0.2128\pm0.0331$ & $0.5348\pm0.0566$ \\
U-Net & $0.7469\pm0.0210$ & $0.5308\pm0.0300$ & $0.3086\pm0.0882$ & $0.4508\pm0.0925$ \\
\multicolumn{5}{@{}p{\linewidth}@{}}{\textbf{Zero-filled I--II}}\\*
Shared fixed classifier & $0.7255\pm0.0219$ & $0.4916\pm0.0241$ & $0.4305\pm0.0554$ & $0.3438\pm0.0320$ \\
\multicolumn{5}{@{}p{\linewidth}@{}}{\textbf{Real 12-lead}}\\*
Shared fixed classifier & $0.9044\pm0.0024$ & $0.7655\pm0.0025$ & $0.1029\pm0.0006$ & $0.7044\pm0.0056$ \\
\multicolumn{5}{@{}p{\linewidth}@{}}{\textbf{Direct I--II}}\\*
ResNet & $0.8733\pm0.0021$ & $0.7147\pm0.0038$ & $0.1180\pm0.0083$ & $0.6644\pm0.0029$ \\
\end{longtable}
\noindent{\footnotesize Results are means $\pm$ sample SD across three fits on 2,158 PTB-XL records from 1,877 patients. Noise and channel-dropout evaluations use the fixed classifier. Reconstruction models use PTB-XL training-fold adaptation; the direct two-lead ResNet is separately trained. AUROC, AUPRC, ECE and F1 are macro averages.\par}\medskip
\endgroup

\clearpage
\begingroup
\small
\setlength{\tabcolsep}{3pt}
\renewcommand{\arraystretch}{1.12}
\setlength{\LTleft}{0pt}
\setlength{\LTright}{0pt}
\setlength{\LTcapwidth}{\linewidth}
\renewcommand{\theHtable}{S9.0}
\begin{longtable}{@{}>{\raggedright\arraybackslash}p{\dimexpr0.270000\linewidth-2\tabcolsep\relax}>{\raggedright\arraybackslash}p{\dimexpr0.150000\linewidth-2\tabcolsep\relax}>{\raggedright\arraybackslash}p{\dimexpr0.150000\linewidth-2\tabcolsep\relax}>{\raggedright\arraybackslash}p{\dimexpr0.150000\linewidth-2\tabcolsep\relax}>{\raggedright\arraybackslash}p{\dimexpr0.140000\linewidth-2\tabcolsep\relax}>{\raggedright\arraybackslash}p{\dimexpr0.140000\linewidth-2\tabcolsep\relax}@{}}
\caption{External lead reconstruction with native and source-adapted weights.}\label{tab:s9}\label{tab:r4_retention}\\
\toprule
\multicolumn{6}{@{}p{\linewidth}@{}}{\textbf{Chapman and LUDB}}\\
Model & RMSE & MAE & PCC & Groups & Waveforms \\
\midrule\endfirsthead
\multicolumn{6}{@{}l}{\footnotesize Supplementary Table~\thetable\ (continued)}\\
\toprule
Model & RMSE & MAE & PCC & Groups & Waveforms \\
\midrule\endhead
\midrule\multicolumn{6}{r@{}}{\footnotesize Continued on next page}\\\endfoot
\bottomrule\endlastfoot
\multicolumn{6}{@{}p{\linewidth}@{}}{\textbf{Chapman; Native I--II}}\\*
CQ 3M & 1.1896 & 0.6607 & 0.7909 & 43,511 & 435,980 \\
CQ 51M & 1.1151 & 0.5799 & 0.8248 & 43,511 & 435,980 \\
CQ 117M & 1.2045 & 0.6762 & 0.7860 & 43,511 & 435,980 \\
\multicolumn{6}{@{}p{\linewidth}@{}}{\textbf{Chapman; Native six-limb}}\\*
CQ 3M & 1.4425 & 0.8315 & 0.7113 & 43,511 & 261,588 \\
CQ 51M & 1.3544 & 0.7833 & 0.7478 & 43,511 & 261,588 \\
CQ 117M & 1.3930 & 0.8013 & 0.7302 & 43,511 & 261,588 \\
\multicolumn{6}{@{}p{\linewidth}@{}}{\textbf{Chapman; PTB-XL-adapted I--II}}\\*
CSFM & 0.5241 & 0.2963 & 0.8503 & 43,511 & 435,980 \\
U-Net & 0.4944 & 0.2569 & 0.8636 & 43,511 & 435,980 \\
CQ 51M & 0.4765 & 0.2468 & 0.8748 & 43,511 & 435,980 \\
CQ 117M & 0.4947 & 0.2581 & 0.8644 & 43,511 & 435,980 \\
\multicolumn{6}{@{}p{\linewidth}@{}}{\textbf{LUDB; Native I--II}}\\*
CQ 3M & 1.1888 & 0.6423 & 0.7934 & 200 & 2,000 \\
CQ 51M & 1.1262 & 0.5889 & 0.8212 & 200 & 2,000 \\
CQ 117M & 1.2175 & 0.6797 & 0.7822 & 200 & 2,000 \\
\multicolumn{6}{@{}p{\linewidth}@{}}{\textbf{LUDB; Native six-limb}}\\*
CQ 3M & 1.3796 & 0.8090 & 0.7405 & 200 & 1,200 \\
CQ 51M & 1.3275 & 0.7849 & 0.7630 & 200 & 1,200 \\
CQ 117M & 1.3559 & 0.7949 & 0.7459 & 200 & 1,200 \\
\multicolumn{6}{@{}p{\linewidth}@{}}{\textbf{LUDB; PTB-XL-adapted I--II}}\\*
CSFM & 0.4900 & 0.2648 & 0.8673 & 200 & 2,000 \\
U-Net & 0.4618 & 0.2309 & 0.8825 & 200 & 2,000 \\
CQ 51M & 0.4504 & 0.2210 & 0.8883 & 200 & 2,000 \\
CQ 117M & 0.4564 & 0.2281 & 0.8853 & 200 & 2,000 \\
\end{longtable}
\noindent{\footnotesize The 20 rows show single-checkpoint estimates. Native inference uses robust-normalized units. Models adapted on PTB-XL use $z$-score units, with no target-cohort training. Metrics are evaluated on the unobserved leads of the 12-lead ECG.\par}
\noindent{\footnotesize External paired tests use the original 48-comparison Holm adjustment (Supplementary Note~\ref{note:statistics}).\par}
\endgroup

\clearpage
\begingroup
\small
\setlength{\tabcolsep}{3pt}
\renewcommand{\arraystretch}{1.12}
\setlength{\LTleft}{0pt}
\setlength{\LTright}{0pt}
\setlength{\LTcapwidth}{\linewidth}
\renewcommand{\theHtable}{S10.0}
\begin{longtable}{@{}>{\raggedright\arraybackslash}p{\dimexpr0.260000\linewidth-2\tabcolsep\relax}>{\raggedright\arraybackslash}p{\dimexpr0.130000\linewidth-2\tabcolsep\relax}>{\raggedright\arraybackslash}p{\dimexpr0.200000\linewidth-2\tabcolsep\relax}>{\raggedright\arraybackslash}p{\dimexpr0.200000\linewidth-2\tabcolsep\relax}>{\raggedright\arraybackslash}p{\dimexpr0.210000\linewidth-2\tabcolsep\relax}@{}}
\caption{VitalDB task adaptation and frozen-representation transfer.}\label{tab:s10}\label{tab:r4_vitaldb}\\
\toprule
\multicolumn{5}{@{}p{\linewidth}@{}}{\textbf{A. Blood-pressure endpoints and inverse waveform prediction}}\\
Model & Endpoint & MAE & RMSE & PCC / $R^2$ \\
\midrule\endfirsthead
\multicolumn{5}{@{}l}{\footnotesize Supplementary Table~\thetable\ (continued)}\\
\toprule
Model & Endpoint & MAE & RMSE & PCC / $R^2$ \\
\midrule\endhead
\midrule\multicolumn{5}{r@{}}{\footnotesize Continued on next page}\\\endfoot
\bottomrule\endlastfoot
\multicolumn{5}{@{}p{\linewidth}@{}}{\textbf{Task adaptation: ECG to blood pressure}}\\*
CSFM & BP average & $12.1606\pm0.0459$ & $17.2401\pm0.0974$ & -- \\
CQ 51M & BP average & $12.0762\pm0.1150$ & $17.0703\pm0.0703$ & -- \\
CQ 117M & BP average & $12.0729\pm0.1242$ & $17.0975\pm0.1161$ & -- \\
\multicolumn{5}{@{}p{\linewidth}@{}}{\textbf{Task adaptation: PPG $\to$ ECG II}}\\*
CSFM & ECG II & $0.5395\pm0.0037$ & $0.8795\pm0.0045$ & $0.4454\pm0.0094$ \\
CQ 51M & ECG II & $0.5289\pm0.0005$ & $0.8717\pm0.0007$ & $0.4537\pm0.0024$ \\
CQ 117M & ECG II & $0.5266\pm0.0001$ & $0.8698\pm0.0013$ & $0.4574\pm0.0018$ \\
\multicolumn{5}{@{}p{\linewidth}@{}}{\textbf{Frozen ECG representations; trained prediction head}}\\*
CQ 3M & SBP & $16.167\pm0.021$ & $22.000\pm0.020$ & $0.0508\pm0.0018$ \\
CQ 3M & DBP & $9.719\pm0.051$ & $13.441\pm0.058$ & $0.0964\pm0.0077$ \\
CQ 3M & MAP & $12.009\pm0.008$ & $16.324\pm0.023$ & $0.0715\pm0.0026$ \\
CQ 51M & SBP & $15.561\pm0.082$ & $21.320\pm0.110$ & $0.1086\pm0.0092$ \\
CQ 51M & DBP & $9.377\pm0.097$ & $12.998\pm0.055$ & $0.1550\pm0.0071$ \\
CQ 51M & MAP & $11.395\pm0.025$ & $15.661\pm0.038$ & $0.1454\pm0.0041$ \\
CQ 117M & SBP & $15.424\pm0.083$ & $21.049\pm0.072$ & $0.1311\pm0.0060$ \\
CQ 117M & DBP & $9.268\pm0.008$ & $12.916\pm0.021$ & $0.1656\pm0.0027$ \\
CQ 117M & MAP & $11.259\pm0.075$ & $15.443\pm0.085$ & $0.1691\pm0.0091$ \\
CSFM & SBP & $16.204\pm0.015$ & $22.035\pm0.055$ & $0.0478\pm0.0048$ \\
CSFM & DBP & $9.746\pm0.010$ & $13.533\pm0.043$ & $0.0839\pm0.0058$ \\
CSFM & MAP & $11.979\pm0.022$ & $16.346\pm0.014$ & $0.0690\pm0.0016$ \\
ECGFounder & SBP & $16.487\pm0.111$ & $22.462\pm0.215$ & $0.0104\pm0.0190$ \\
ECGFounder & DBP & $10.130\pm0.090$ & $13.905\pm0.123$ & $0.0328\pm0.0171$ \\
ECGFounder & MAP & $12.455\pm0.016$ & $16.876\pm0.049$ & $0.0077\pm0.0058$ \\
\multicolumn{5}{@{}p{\linewidth}@{}}{\textbf{Frozen PPG representations; trained prediction head}}\\*
CQ 3M & SBP & $14.109\pm0.061$ & $19.839\pm0.039$ & $0.2281\pm0.0030$ \\
CQ 3M & DBP & $9.112\pm0.013$ & $12.804\pm0.018$ & $0.1800\pm0.0023$ \\
CQ 3M & MAP & $10.519\pm0.018$ & $14.750\pm0.009$ & $0.2419\pm0.0009$ \\
CQ 51M & SBP & $13.742\pm0.051$ & $19.353\pm0.080$ & $0.2655\pm0.0060$ \\
CQ 51M & DBP & $8.855\pm0.012$ & $12.380\pm0.014$ & $0.2334\pm0.0018$ \\
CQ 51M & MAP & $10.137\pm0.018$ & $14.233\pm0.014$ & $0.2941\pm0.0014$ \\
CQ 117M & SBP & $13.817\pm0.019$ & $19.537\pm0.021$ & $0.2514\pm0.0016$ \\
CQ 117M & DBP & $8.981\pm0.026$ & $12.538\pm0.028$ & $0.2138\pm0.0035$ \\
CQ 117M & MAP & $10.272\pm0.016$ & $14.403\pm0.009$ & $0.2772\pm0.0009$ \\
CSFM & SBP & $14.223\pm0.023$ & $19.926\pm0.015$ & $0.2213\pm0.0011$ \\
CSFM & DBP & $9.064\pm0.016$ & $12.673\pm0.004$ & $0.1967\pm0.0005$ \\
CSFM & MAP & $10.503\pm0.025$ & $14.685\pm0.029$ & $0.2486\pm0.0030$ \\
PaPaGei-S & SBP & $15.760\pm0.023$ & $21.608\pm0.017$ & $0.0843\pm0.0015$ \\
PaPaGei-S & DBP & $9.948\pm0.015$ & $13.633\pm0.032$ & $0.0703\pm0.0043$ \\
PaPaGei-S & MAP & $11.772\pm0.042$ & $16.044\pm0.028$ & $0.1031\pm0.0031$ \\
\end{longtable}
\noindent{\footnotesize Values are means $\pm$ sample SD across three downstream fits. BP targets are the ABP 95th percentile (SBP), 5th percentile (DBP) and mean (MAP); BP errors are in mmHg; task-level BP errors average the three targetwise errors. Inverse ECG waveform errors are in normalized amplitude units. BP evaluations use 1,550 records from 258 patients. A dash denotes an unavailable or inapplicable metric. Supplementary Methods give endpoint eligibility for ECG- and PPG-based probes.\par}\medskip
\endgroup

\clearpage
\begingroup
\small
\setlength{\tabcolsep}{3pt}
\renewcommand{\arraystretch}{1.12}
\setlength{\LTleft}{0pt}
\setlength{\LTright}{0pt}
\setlength{\LTcapwidth}{\linewidth}
\renewcommand{\theHtable}{S11.0}
\begin{longtable}{@{}>{\raggedright\arraybackslash}p{\dimexpr0.360000\linewidth-2\tabcolsep\relax}>{\raggedright\arraybackslash}p{\dimexpr0.213333\linewidth-2\tabcolsep\relax}>{\raggedright\arraybackslash}p{\dimexpr0.213333\linewidth-2\tabcolsep\relax}>{\raggedright\arraybackslash}p{\dimexpr0.213333\linewidth-2\tabcolsep\relax}@{}}
\caption{Cohort inventories and pretraining-data scaling.}\label{tab:s11}\\
\toprule
\multicolumn{4}{@{}p{\linewidth}@{}}{\textbf{A. Pretraining window inventory}}\\
Source & All windows & Training & Validation \\
\midrule\endfirsthead
\multicolumn{4}{@{}l}{\footnotesize Supplementary Table~\thetable\ (continued)}\\
\toprule
Source & All windows & Training & Validation \\
\midrule\endhead
\midrule\multicolumn{4}{r@{}}{\footnotesize Continued on next page}\\\endfoot
\bottomrule\endlastfoot
MIMIC-III-WDB & 346,613 & 329,338 & 17,275 \\
MIMIC-IV-ECG & 794,920 & 755,094 & 39,826 \\
CODE-15\% & 345,797 & 328,396 & 17,401 \\
VitalDB & 16,738,401 & 15,901,616 & 836,785 \\
Total & 18,225,731 & 17,314,444 & 911,287 \\
\end{longtable}
\renewcommand{\theHtable}{S11.1}
\addtocounter{table}{-1}
\begin{longtable}{@{}>{\raggedright\arraybackslash}p{\dimexpr0.360000\linewidth-2\tabcolsep\relax}>{\raggedright\arraybackslash}p{\dimexpr0.213333\linewidth-2\tabcolsep\relax}>{\raggedright\arraybackslash}p{\dimexpr0.213333\linewidth-2\tabcolsep\relax}>{\raggedright\arraybackslash}p{\dimexpr0.213333\linewidth-2\tabcolsep\relax}@{}}
\toprule
\multicolumn{4}{@{}p{\linewidth}@{}}{\textbf{B. Processed downstream populations}}\\
Dataset & Split & Records/windows & Groups \\
\midrule\endfirsthead
\multicolumn{4}{@{}l}{\footnotesize Supplementary Table~\thetable\ (continued)}\\
\toprule
Dataset & Split & Records/windows & Groups \\
\midrule\endhead
\midrule\multicolumn{4}{r@{}}{\footnotesize Continued on next page}\\\endfoot
\bottomrule\endlastfoot
ptbxl & train & 17,418 & 15,023 \\
ptbxl & val & 2,183 & 1,942 \\
ptbxl & test & 2,198 & 1,904 \\
vitaldb & val & 3,872 & 466 \\
vitaldb & train & 30,625 & 3,671 \\
vitaldb & test & 3,832 & 469 \\
chapman & train & 34,886 & 34,809 \\
chapman & val & 4,354 & 4,351 \\
chapman & test & 4,358 & 4,351 \\
ludb & test & 200 & 200 \\
\end{longtable}
\renewcommand{\theHtable}{S11.2}
\addtocounter{table}{-1}
\begin{longtable}{@{}>{\raggedright\arraybackslash}p{\dimexpr0.300000\linewidth-2\tabcolsep\relax}>{\raggedright\arraybackslash}p{\dimexpr0.135000\linewidth-2\tabcolsep\relax}>{\raggedright\arraybackslash}p{\dimexpr0.135000\linewidth-2\tabcolsep\relax}>{\raggedright\arraybackslash}p{\dimexpr0.130000\linewidth-2\tabcolsep\relax}>{\raggedright\arraybackslash}p{\dimexpr0.150000\linewidth-2\tabcolsep\relax}>{\raggedright\arraybackslash}p{\dimexpr0.150000\linewidth-2\tabcolsep\relax}@{}}
\toprule
\multicolumn{6}{@{}p{\linewidth}@{}}{\textbf{C. Nested training subsets}}\\
Nominal group fraction & MIMIC-III & MIMIC-IV ECG & CODE-15\% & VitalDB & Total \\
\midrule\endfirsthead
\multicolumn{6}{@{}l}{\footnotesize Supplementary Table~\thetable\ (continued)}\\
\toprule
Nominal group fraction & MIMIC-III & MIMIC-IV ECG & CODE-15\% & VitalDB & Total \\
\midrule\endhead
\midrule\multicolumn{6}{r@{}}{\footnotesize Continued on next page}\\\endfoot
\bottomrule\endlastfoot
10\% & 31,946 & 75,510 & 33,024 & 1,643,013 & 1,783,493 \\
25\% & 83,693 & 188,774 & 82,264 & 4,014,568 & 4,369,299 \\
50\% & 165,612 & 377,547 & 164,592 & 7,970,823 & 8,678,574 \\
100\% & 329,338 & 755,094 & 328,396 & 15,901,616 & 17,314,444 \\
\end{longtable}
\renewcommand{\theHtable}{S11.3}
\addtocounter{table}{-1}
\begin{longtable}{@{}>{\raggedright\arraybackslash}p{\dimexpr0.190000\linewidth-2\tabcolsep\relax}>{\raggedright\arraybackslash}p{\dimexpr0.270000\linewidth-2\tabcolsep\relax}>{\raggedright\arraybackslash}p{\dimexpr0.270000\linewidth-2\tabcolsep\relax}>{\raggedright\arraybackslash}p{\dimexpr0.270000\linewidth-2\tabcolsep\relax}@{}}
\toprule
\multicolumn{4}{@{}p{\linewidth}@{}}{\textbf{D. Diagnostic data-scaling results}}\\
Data fraction & AUROC & AUPRC & ECE \\
\midrule\endfirsthead
\multicolumn{4}{@{}l}{\footnotesize Supplementary Table~\thetable\ (continued)}\\
\toprule
Data fraction & AUROC & AUPRC & ECE \\
\midrule\endhead
\midrule\multicolumn{4}{r@{}}{\footnotesize Continued on next page}\\\endfoot
\bottomrule\endlastfoot
\multicolumn{4}{@{}p{\linewidth}@{}}{\textbf{51M; 12-lead}}\\*
10\% & $0.9040\pm0.0004$ & $0.7603\pm0.0008$ & $0.0975\pm0.0006$ \\
25\% & $0.9031\pm0.0018$ & $0.7636\pm0.0030$ & $0.1001\pm0.0041$ \\
50\% & $0.9041\pm0.0004$ & $0.7658\pm0.0010$ & $0.0947\pm0.0010$ \\
100\% & $0.9060\pm0.0011$ & $0.7656\pm0.0035$ & $0.0968\pm0.0037$ \\
\multicolumn{4}{@{}p{\linewidth}@{}}{\textbf{51M; I--II}}\\*
10\% & $0.8714\pm0.0009$ & $0.6961\pm0.0022$ & $0.1230\pm0.0065$ \\
25\% & $0.8765\pm0.0009$ & $0.7129\pm0.0023$ & $0.1232\pm0.0062$ \\
50\% & $0.8759\pm0.0002$ & $0.7063\pm0.0006$ & $0.1300\pm0.0026$ \\
100\% & $0.8763\pm0.0007$ & $0.7116\pm0.0020$ & $0.1229\pm0.0063$ \\
\multicolumn{4}{@{}p{\linewidth}@{}}{\textbf{117M; 12-lead}}\\*
10\% & $0.9021\pm0.0009$ & $0.7584\pm0.0021$ & $0.0974\pm0.0015$ \\
25\% & $0.9081\pm0.0018$ & $0.7707\pm0.0038$ & $0.0960\pm0.0046$ \\
50\% & $0.9051\pm0.0012$ & $0.7708\pm0.0010$ & $0.0941\pm0.0040$ \\
100\% & $0.9064\pm0.0004$ & $0.7725\pm0.0016$ & $0.0953\pm0.0039$ \\
\multicolumn{4}{@{}p{\linewidth}@{}}{\textbf{117M; I--II}}\\*
10\% & $0.8740\pm0.0004$ & $0.7012\pm0.0005$ & $0.1237\pm0.0049$ \\
25\% & $0.8745\pm0.0005$ & $0.7049\pm0.0008$ & $0.1271\pm0.0035$ \\
50\% & $0.8773\pm0.0012$ & $0.7125\pm0.0035$ & $0.1354\pm0.0123$ \\
100\% & $0.8768\pm0.0002$ & $0.7157\pm0.0009$ & $0.1266\pm0.0034$ \\
\end{longtable}
\noindent{\footnotesize PTB-XL frozen linear probes use the same official folds and 2,158 test records. Values are means $\pm$ sample SD across three downstream fits (seeds 42, 123 and 2026) for each fixed pretrained checkpoint. There was one pretraining run per scale and data fraction.\par}\medskip
\renewcommand{\theHtable}{S11.4}
\addtocounter{table}{-1}
\begin{longtable}{@{}>{\raggedright\arraybackslash}p{\dimexpr0.300000\linewidth-2\tabcolsep\relax}>{\raggedright\arraybackslash}p{\dimexpr0.080000\linewidth-2\tabcolsep\relax}>{\raggedright\arraybackslash}p{\dimexpr0.155000\linewidth-2\tabcolsep\relax}>{\raggedright\arraybackslash}p{\dimexpr0.155000\linewidth-2\tabcolsep\relax}>{\raggedright\arraybackslash}p{\dimexpr0.155000\linewidth-2\tabcolsep\relax}>{\raggedright\arraybackslash}p{\dimexpr0.155000\linewidth-2\tabcolsep\relax}@{}}
\toprule
\multicolumn{6}{@{}p{\linewidth}@{}}{\textbf{E. Seven-task normalized RMSE across all four data fractions}}\\
Task & Scale & 10\% & 25\% & 50\% & 100\% \\
\midrule\endfirsthead
\multicolumn{6}{@{}l}{\footnotesize Supplementary Table~\thetable\ (continued)}\\
\toprule
Task & Scale & 10\% & 25\% & 50\% & 100\% \\
\midrule\endhead
\midrule\multicolumn{6}{r@{}}{\footnotesize Continued on next page}\\\endfoot
\bottomrule\endlastfoot
Random-patch imputation & 51M & 0.89056 & 0.82634 & 0.78991 & 0.77983 \\
Random-patch imputation & 117M & 0.93148 & 0.82816 & 0.78587 & 0.77893 \\
Full-channel reconstruction & 51M & 1.13313 & 1.11144 & 1.10500 & 1.09497 \\
Full-channel reconstruction & 117M & 1.13676 & 1.11189 & 1.09679 & 1.09113 \\
ECG $\to$ PPG & 51M & 0.80063 & 0.78219 & 0.77612 & 0.77204 \\
ECG $\to$ PPG & 117M & 0.79365 & 0.78275 & 0.77408 & 0.76869 \\
PPG $\to$ ECG II & 51M & 1.61697 & 1.59366 & 1.58933 & 1.58156 \\
PPG $\to$ ECG II & 117M & 1.62001 & 1.59613 & 1.58131 & 1.57494 \\
ECG $\to$ ABP & 51M & 0.90510 & 0.89588 & 0.87958 & 0.85519 \\
ECG $\to$ ABP & 117M & 0.92002 & 0.89584 & 0.86627 & 0.84764 \\
PPG $\to$ ABP & 51M & 0.87002 & 0.85477 & 0.83945 & 0.83496 \\
PPG $\to$ ABP & 117M & 0.87899 & 0.84357 & 0.83483 & 0.83081 \\
ECG + PPG $\to$ ABP & 51M & 0.82947 & 0.80707 & 0.79235 & 0.77481 \\
ECG + PPG $\to$ ABP & 117M & 0.84202 & 0.80871 & 0.78449 & 0.76743 \\
\end{longtable}
\noindent{\footnotesize RMSE is reported in normalized amplitude units. The same evaluated target set is retained across fractions and scales within each task.\par}\medskip
\renewcommand{\theHtable}{S11.5}
\addtocounter{table}{-1}
\begin{longtable}{@{}>{\raggedright\arraybackslash}p{\dimexpr0.300000\linewidth-2\tabcolsep\relax}>{\raggedright\arraybackslash}p{\dimexpr0.080000\linewidth-2\tabcolsep\relax}>{\raggedright\arraybackslash}p{\dimexpr0.155000\linewidth-2\tabcolsep\relax}>{\raggedright\arraybackslash}p{\dimexpr0.155000\linewidth-2\tabcolsep\relax}>{\raggedright\arraybackslash}p{\dimexpr0.155000\linewidth-2\tabcolsep\relax}>{\raggedright\arraybackslash}p{\dimexpr0.155000\linewidth-2\tabcolsep\relax}@{}}
\toprule
\multicolumn{6}{@{}p{\linewidth}@{}}{\textbf{F. Physical-unit ABP RMSE (mmHg)}}\\
Task & Scale & 10\% & 25\% & 50\% & 100\% \\
\midrule\endfirsthead
\multicolumn{6}{@{}l}{\footnotesize Supplementary Table~\thetable\ (continued)}\\
\toprule
Task & Scale & 10\% & 25\% & 50\% & 100\% \\
\midrule\endhead
\midrule\multicolumn{6}{r@{}}{\footnotesize Continued on next page}\\\endfoot
\bottomrule\endlastfoot
ECG $\to$ ABP & 51M & 22.63 & 22.40 & 21.99 & 21.38 \\
ECG $\to$ ABP & 117M & 23.00 & 22.40 & 21.66 & 21.19 \\
PPG $\to$ ABP & 51M & 21.75 & 21.37 & 20.99 & 20.87 \\
PPG $\to$ ABP & 117M & 21.97 & 21.09 & 20.87 & 20.77 \\
ECG + PPG $\to$ ABP & 51M & 20.74 & 20.18 & 19.81 & 19.37 \\
ECG + PPG $\to$ ABP & 117M & 21.05 & 20.22 & 19.61 & 19.19 \\
\end{longtable}
\noindent{\footnotesize At each model scale, the full-corpus checkpoint had lower group-averaged RMSE and higher group-averaged PCC than each smaller-fraction checkpoint for all seven tasks (Holm-adjusted $P<0.05$ across 84 tests). Supplementary Fig.~\ref{fig:s-r6-paired} shows the paired effects and intervals.\par}
\endgroup

\clearpage
\begingroup
\small
\setlength{\tabcolsep}{3pt}
\renewcommand{\arraystretch}{1.12}
\setlength{\LTleft}{0pt}
\setlength{\LTright}{0pt}
\setlength{\LTcapwidth}{\linewidth}
\renewcommand{\theHtable}{S12.0}
\begin{longtable}{@{}>{\raggedright\arraybackslash}p{\dimexpr0.080000\linewidth-2\tabcolsep\relax}>{\raggedright\arraybackslash}p{\dimexpr0.160000\linewidth-2\tabcolsep\relax}>{\raggedright\arraybackslash}p{\dimexpr0.155000\linewidth-2\tabcolsep\relax}>{\raggedright\arraybackslash}p{\dimexpr0.130000\linewidth-2\tabcolsep\relax}>{\raggedright\arraybackslash}p{\dimexpr0.160000\linewidth-2\tabcolsep\relax}>{\raggedright\arraybackslash}p{\dimexpr0.170000\linewidth-2\tabcolsep\relax}>{\raggedright\arraybackslash}p{\dimexpr0.145000\linewidth-2\tabcolsep\relax}@{}}
\caption{Waveform prediction under test-time signal degradation.}\label{tab:s12}\\
\toprule
\multicolumn{7}{@{}p{\linewidth}@{}}{\textbf{A. Clean and equal-condition perturbed performance}}\\
Scale & Clean RMSE & Perturbed RMSE & Increase (\%) & Clean PCC & Perturbed PCC & Conditions \\
\midrule\endfirsthead
\multicolumn{7}{@{}l}{\footnotesize Supplementary Table~\thetable\ (continued)}\\
\toprule
Scale & Clean RMSE & Perturbed RMSE & Increase (\%) & Clean PCC & Perturbed PCC & Conditions \\
\midrule\endhead
\midrule\multicolumn{7}{r@{}}{\footnotesize Continued on next page}\\\endfoot
\bottomrule\endlastfoot
\multicolumn{7}{@{}p{\linewidth}@{}}{\textbf{ECG + PPG $\to$ ABP; mmHg}}\\*
117M & 16.2789 & 25.9398 & 59.35 & 0.9128 & 0.4390 & 18 \\
3M & 20.9394 & 26.1778 & 25.02 & 0.8496 & 0.5868 & 18 \\
51M & 15.7241 & 25.6499 & 63.12 & 0.9062 & 0.5842 & 18 \\
\multicolumn{7}{@{}p{\linewidth}@{}}{\textbf{ECG $\to$ PPG; normalized amplitude}}\\*
117M & 0.7579 & 0.9922 & 30.91 & 0.7079 & 0.2519 & 14 \\
3M & 0.8373 & 0.9497 & 13.42 & 0.6224 & 0.3830 & 14 \\
51M & 0.7618 & 0.9325 & 22.41 & 0.7053 & 0.4174 & 14 \\
\multicolumn{7}{@{}p{\linewidth}@{}}{\textbf{Full-channel reconstruction; normalized amplitude}}\\*
117M & 0.7213 & 1.9574 & 171.39 & 0.9261 & 0.1827 & 16 \\
3M & 0.8020 & 1.5131 & 88.66 & 0.9098 & 0.6210 & 16 \\
51M & 0.7199 & 1.6962 & 135.63 & 0.9267 & 0.5067 & 16 \\
\multicolumn{7}{@{}p{\linewidth}@{}}{\textbf{PPG $\to$ ECG II; normalized amplitude}}\\*
117M & 1.5260 & 1.7288 & 13.29 & 0.4189 & 0.0479 & 14 \\
3M & 1.6372 & 1.7277 & 5.53 & 0.2869 & 0.1223 & 14 \\
51M & 1.5565 & 1.7241 & 10.77 & 0.3893 & 0.1490 & 14 \\
\end{longtable}
\noindent{\footnotesize Non-clean perturbation conditions receive equal weight within each task. Relative increases compare each condition with its matched clean target set and are then averaged. Means across perturbation conditions describe test-time sensitivity; they are not confidence intervals or across-seed SD. All four evaluated tasks and all three scales are included. Supplementary Fig.~\ref{fig:s-r6-perturbations} shows individual conditions.\par}
\renewcommand{\theHtable}{S12.1}
\addtocounter{table}{-1}
\begin{longtable}{@{}>{\raggedright\arraybackslash}p{\dimexpr0.360000\linewidth-2\tabcolsep\relax}>{\raggedright\arraybackslash}p{\dimexpr0.320000\linewidth-2\tabcolsep\relax}>{\raggedright\arraybackslash}p{\dimexpr0.320000\linewidth-2\tabcolsep\relax}@{}}
\toprule
\multicolumn{3}{@{}p{\linewidth}@{}}{\textbf{B. Perturbation definitions}}\\
Perturbation & Settings & Implementation \\
\midrule\endfirsthead
\multicolumn{3}{@{}l}{\footnotesize Supplementary Table~\thetable\ (continued)}\\
\toprule
Perturbation & Settings & Implementation \\
\midrule\endhead
\midrule\multicolumn{3}{r@{}}{\footnotesize Continued on next page}\\\endfoot
\bottomrule\endlastfoot
Gaussian noise & SNR 20 or 10 dB & Independent Gaussian samples, scaled by input mean-square power \\
Baseline drift & 0.25 or 0.50 input SD & Sinusoid, frequency U(0.15,0.35) Hz and random phase \\
Power-line condition & 0.10 or 0.20 input SD & Implemented 50-Hz sinusoid on the 100-Hz sample grid \\
Contiguous dropout & 25\% or 50\% of window & Zero contiguous segment with seeded start per context channel \\
Amplitude clipping & 0.50 or 1.00 input SD & Clip around each input channel's mean \\
Context time shift & -200, -100, +100, +200 ms & Shift context and zero-fill boundaries; target unchanged \\
ECG lead loss & 3 or 6 available ECG channels & Seeded lead selection; remove from context mask \\
Modality loss & All ECG or all PPG & Remove the designated modality from the context mask \\
\end{longtable}
\noindent{\footnotesize Extended Data Table~\ref{tab:r6_scaling} reports checkpoint resource measurements.\par}
\endgroup

\clearpage
\section*{Supplementary Methods}

\subsection*{Input adapters and normalization}\label{sm:input-adapters}
Sampling-grid adapters preserved the duration and identity of observed signals. For the eight-second clinical CSFM input, 800 samples at 100\,Hz were linearly interpolated to 2,000 values and padded by 250 values at each end. Only patches 10--89 were visible to the backbone. For four-second contexts, 400 values were interpolated to 1,000, with 250 left-padding and 1,250 right-padding values; the visible patch range was 10--49. The dense head produced the requested 400-sample target. CardioQuery placed the four-second input in the first 400 positions of its 800-sample grid and selected only the corresponding first 16 context and target patches. Padding therefore contributed no additional measured context.

UniCardio used the released no-compression architecture and checkpoint. Each four-second input was interpolated to its 500-value modality slot, with ECG, PPG and ABP placed in the released slot order. Only designated observed slots supplied measurements. During adaptation, only the selected target was mixed with diffusion noise according to the sampled diffusion step; other unobserved slots were initialized as required by the conditional routine. The original noise-prediction MSE was retained. During inference, eight generated trajectories were averaged and interpolated to 400 samples. This procedure evaluated transfer on the shared benchmark rather than reproducing the data protocol of the original UniCardio study.

The PTB-XL frozen-probe implementation supplied standardized visible leads directly to the local encoder. The later external-cohort and single-modality adapter additionally matched the local pretrained amplitude convention by recomputing robust normalization from visible channels only. ECGFounder input was resampled from the shared 100-Hz view to 500\,Hz, processed using a 50-Hz notch filter (quality factor 30), a fourth-order 0.67--40-Hz bandpass filter and subtraction of a 201-sample median-filter baseline, then standardized over visible input values. Eight-second recordings were padded to the released ten-second input length. Reduced multilead layouts retained lead identity and zero-filled unavailable lead positions; single-ECG transfer used the released single-lead checkpoint. PaPaGei-S used its PPG preprocessing path with a fourth-order 0.5--12-Hz filter, PPG smoothing, resampling to 125\,Hz and channel standardization. The released feature extractors remained frozen during linear-probe evaluation.

The fixed ABP transformation for native CardioQuery was $(x-80)/25$ and its inverse was $25\widehat{x}+80$. The controlled four-second adaptation transformation was $(x-100)/50$ and its inverse was $50\widehat{x}+100$. Frozen direct checkpoints retained their native inverse even when evaluated on benchmark inputs. Target-waveform normalization statistics were not used to rescale predictions. SBP, DBP and MAP in the downstream regression tasks were defined as the measured ABP window's 95th percentile, 5th percentile and arithmetic mean. These percentile labels were distinct from beatwise peak-pressure estimates.

\subsection*{Optimization and parameter states}
The supervised U-Net had four feature levels of widths 64, 128, 256 and 512. Each level used two kernel-seven convolutions with group normalization (eight groups) and GELU. Average pooling reduced the temporal grid; linear interpolation, concatenated skip connections and convolutional blocks restored resolution, followed by a kernel-one output projection. The ResNet reference used a kernel-15 stride-two input convolution, batch normalization, ReLU and max pooling, followed by four stages with two residual blocks each and widths 64, 128, 256 and 512. Residual convolutions used kernel seven, and temporal averaging preceded the output layer. Both references were trained from random initialization for the designated task.

Pretraining used a source-balanced sampled epoch rather than a complete pass over the unique-window inventory. Each epoch drew 192,000 windows with replacement. The 51M model used two GPUs, microbatch size eight per GPU and 16 accumulation steps; the 117M model used microbatch size four and 32 accumulation steps. Both had effective batch size 256. Periodic checkpoint selection used fixed validation random seeds and at most 512 or 1,024 batches per rank for the 51M or 117M model, respectively. Both limits corresponded to at most 8,192 validation windows across the two ranks. Final native task evaluation used the full 911,287-window validation inventory, subject to task eligibility.

Four-second deterministic waveform adaptation updated the existing CardioQuery encoder--decoder, CSFM backbone and dense head, or U-Net parameters. MSE was evaluated on the requested target waveform. The shared training utility clipped gradient norms at 1.0 and used cosine learning-rate decay to one tenth of the starting rate. Frozen representation transfer updated only the linear probe. Original PTB-XL fits used batch size 16; the external-cohort and single-modality linear probes used batch size 256. Supervised ResNet comparisons on the added external cohort used batch size 32. These fits shared the stated learning-rate candidate count and validation-based selection but retained their documented batch sizes.

For reconstruction-assisted diagnosis, the reconstruction network was first trained on source-fold waveform targets, without diagnostic labels in that optimization objective. The unchanged observed leads and predicted missing leads were concatenated to construct completed ECGs. The fixed diagnostic condition reused the real-twelve-lead reference ResNet and its validation-selected thresholds. The adapted diagnostic condition trained a separate ResNet on completed training ECGs from random initialization. Thus classifier adaptation did not denote a frozen reconstruction model's decoder, or fine-tuning of the fixed reference classifier.

Task-adapted VitalDB scalar prediction updated the encoder and a linear output layer. The model normalized regression labels using training-set statistics. Frozen single-modality probes instead standardized fixed features and trained a linear map to standardized targets. The added age probes retained ages 18--100 years, BMI probes retained BMI 10--70, and sex probes required labels in $\{0,1\}$. BP probes required available, finite ABP targets. Their test counts were 3,800 windows/465 patients for age, 3,832/469 for BMI and sex, and 1,550/258 for each BP endpoint, for both ECG-only and PPG-only inputs.

\subsection*{Patient calibration}\label{sm:patient-calibration}
The calibration analysis assessed additional supervised adaptation within patients who were held out from the population-level task fit. It started from the seed-42 task-adapted ECG--PPG-to-ABP checkpoint. The original eight-second test windows were allocated before splitting into four-second halves. Within each patient, source windows were ordered by recording time and overlapping windows were removed; patients required at least three disjoint eligible windows. A deterministic patient-specific shuffle allocated at least one window to calibration validation and one to evaluation. The target evaluation fraction was 10\%, with validation assigned 20\% of the remaining windows. Rounding and minimum-size rules produced 1,029 training, 263 validation and 258 evaluation eight-second windows across 258 patients. This corresponded to 2,058, 526 and 516 four-second contexts.

The resulting evaluation contained two contexts per patient. The same evaluation identifiers were used before and after calibration. All model parameters were eligible for updating; this was additional task fine-tuning rather than an affine output correction. Three calibration fits (42, 123 and 2026) used up to 20 epochs, batch size four, patience eight, weight decay 0.05 and learning-rate candidates $\{10^{-5},3\times10^{-5},10^{-4}\}$. Validation waveform MSE selected the fit. Calibration patients were shared across its training, validation and evaluation partitions by design, while their waveform windows were disjoint. This protocol assessed within-patient calibration and was separate from the patient-disjoint population comparison.

\subsection*{Architecture and query implementation details}
The implementation reserved 16 channel-identity embeddings, 100 modality-identity embeddings, four signal-state embeddings and nine task-identity embeddings. Seven task identities were active in the reported pretraining objective; the denoising and forecasting identifiers were unused. Four modality projection/output slots were implemented, of which ECG, PPG and ABP supplied the three reported modalities and the remaining slot was a fallback. Reported parameter counts include these reserved parameters. The multiscale branch width was 33 for 51M and 53 for 117M. Linear-stem ablations replaced the shared nonlinear feature branches and subsequent projectors with modality-specific kernel-25, stride-25 linear convolutions followed by layer normalization.

The signal-state index was zero for available clean channels and two for unavailable channels in the pretraining loader. Quality was one or zero according to availability, and recorded sampling rate was supplied to the metadata projection. In perturbation evaluation, state three marked altered input and quality was reduced according to the corruption rule. Query identity mismatch changed only the channel and modality terms in the query sum. It did not change target waveform placement, output-head routing, encoder metadata or the modality pairs used by the temporal-bias mask. The bias-strength experiment multiplied the already-learned attention bias, with all other weights unchanged.

\subsection*{Implementation of test-time perturbations}

Random perturbations used a deterministic seed derived from the sample identifier, the perturbation condition and the base seed 3457. For altered channels that remained observable, the signal-state identifier was set to three and the quality value was capped at 0.25. Removed channels were assigned zero quality and excluded from the encoder context mask. A perturbed input was eligible for evaluation only if some observed context remained. The ranges reported across perturbations give the minimum and maximum over eligible conditions.

\clearpage\newcounter{suppnote}\refstepcounter{suppnote}\section*{Supplementary Note 1. Statistical endpoints and correction families}\label{note:statistics}
\noindent\textbf{Waveform aggregation.}
Let $e_w$, $r_w$ and $n_w$ denote the MSE, PCC and number of evaluated samples for waveform $w$. Across $W$ waveforms, native RMSE was $\sqrt{\sum_w e_w/W}$ and mean PCC was $\sum_w r_w/W$. For group-balanced waveform RMSE, we first averaged $\sqrt{e_w}$ within each patient or source-specific group and then averaged these group means with equal weight. Robustness analyses that pooled unequal target lengths used sample-weighted RMSE, $\sqrt{\sum_w n_w e_w/\sum_w n_w}$.

\medskip
\noindent\textbf{Native prediction and inference-time interventions.}
Paired differences in native RMSE and mean PCC used cluster-robust influence-function standard errors, with the delta method for RMSE and $t$ inference with $G-1$ degrees of freedom for $G$ groups. Separate Holm families covered the 117M versus 51M comparison (14 contrasts), query interventions (56) and full versus disabled temporal bias (28). Sensitivity analyses weighted groups equally. The group-balanced query analysis used a separate 56-contrast family. For query effects displayed as percentage changes in RMSE, the reported $P$ values refer to the corresponding absolute-RMSE contrasts.

\medskip
\noindent\textbf{Retrained architectural ablations.}
Paired $t$ tests compared group-mean waveform RMSE and PCC across 56 contrasts in one Holm family. Absolute-effect intervals used 2,000 paired group-bootstrap draws. Relative RMSE effects in Figure~\ref{fig:cardioquery-r3} used paired delta-method $t$ intervals.

\medskip
\noindent\textbf{Four-second cross-modal benchmark.}
Comparisons between adapted models used equal-patient MSE differences, percentile intervals from 2,000 paired patient-bootstrap draws and tests based on a centred bootstrap null distribution (18 Holm-adjusted contrasts). Direct predictions were also compared with adapted CSFM and with each model's own adapted predictions. These equal-patient MSE comparisons used 20,000 patient-level sign flips for testing and 20,000 paired patient-bootstrap draws for percentile intervals, with a separate six-contrast Holm family for each comparator.

For the window-weighted RMSE and mean PCC contrasts relative to CSFM in Figure~\ref{fig:cardioquery-r2}, we resampled the same patients jointly across models and fits. Intervals and centred-null tests used 20,000 paired patient-cluster bootstrap draws (24 Holm-adjusted contrasts). Own-model adaptation gains measured the within-patient reduction in RMSE from direct inference to the mean of three adapted fits. Calibration gains measured the within-patient reduction in ABP waveform MAE from the task-adapted checkpoint to the mean of three calibrated fits. Both analyses used 20,000 patient-level sign flips for testing and 20,000 paired patient-bootstrap draws for intervals, with separate Holm families of six and three contrasts, respectively.

\medskip
\noindent\textbf{Clinical transfer and external reconstruction.}
Patient-paired comparisons of PTB-XL diagnostic performance and reconstruction-assisted diagnosis used 2,000 patient-cluster bootstrap draws. Within each draw, each patient's resampling weight was divided by their record count, and the resulting metrics were averaged across the three fixed fits. These comparisons retained the original 28-contrast clinical Holm family. External lead reconstruction used equal-group differences in waveform MSE, 4,000 paired patient or group bootstrap draws and the original 48-contrast family. Frozen-probe summaries and aligned ECGFounder estimates were descriptive unless a paired test was reported.

\medskip
\noindent\textbf{Pretraining-data fractions.}
For diagnostic transfer at 25\% versus 100\% of the pretraining data, we recomputed AUROC for each of three fixed fits within each of 4,000 patient-cluster bootstrap draws and averaged across fits. We report unadjusted 95\% intervals and 98.75\% intervals accounting for four contrasts. This analysis used interval estimates only. For waveform prediction, paired group-level $t$ tests compared the full corpus with each smaller fraction using group-mean RMSE and PCC differences. The Holm family contained 84 contrasts across two model scales, three fraction comparisons, seven tasks and two metrics. The 95\% intervals used 2,000 paired group-bootstrap draws. RMSE contrasts and their interval endpoints were oriented so that positive values indicate lower error with the full corpus.

\medskip
The accompanying source data report individual contrasts, confidence intervals, raw and adjusted $P$ values, and comparison families.

\clearpage\setcounter{figure}{0}\renewcommand{\thefigure}{S\arabic{figure}}\renewcommand{\theHfigure}{supp.\arabic{figure}}
\begin{figure*}[p]
    \centering
    \includegraphics[width=\textwidth]{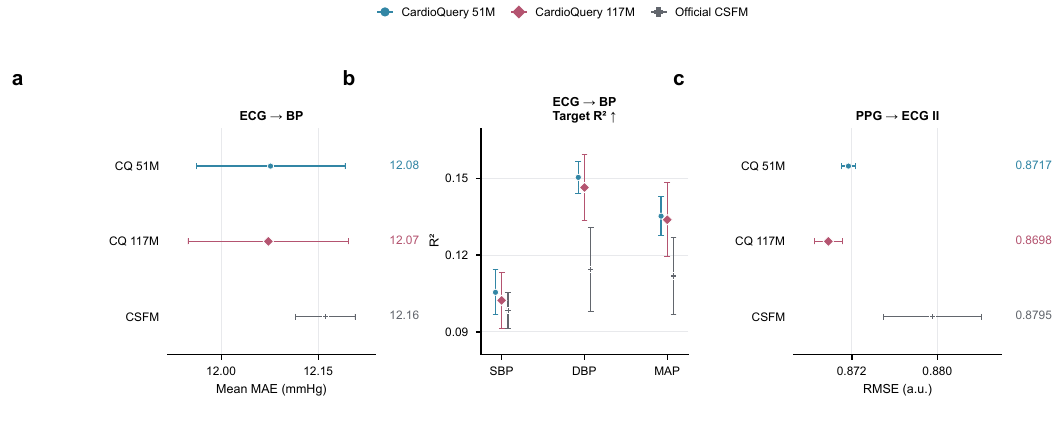}
    \caption{\textbf{Task adaptation on VitalDB.} \textbf{a}, Mean MAE across SBP, DBP and MAP for ECG-based blood-pressure estimation. \textbf{b}, Endpoint-specific $R^2$ for the same models. \textbf{c}, Normalized waveform RMSE for PPG-to-ECG-II reconstruction. Comparisons include CardioQuery 51M, CardioQuery 117M and Official CSFM Base. Points and error bars show means and sample SD across three downstream fits (seeds 42, 123 and 2026). The blood-pressure test set contains 1,550 records from 258 patients; SBP, DBP and MAP are defined by the 95th percentile, 5th percentile and mean of reference ABP, respectively. Numeric annotations in \textbf{a,c} report mean performance.}
    \label{fig:s4-task-adaptation}
\end{figure*}
\clearpage
\clearpage
\begin{figure*}[p]
\centering
\includegraphics[width=\textwidth,height=0.68\textheight,keepaspectratio]{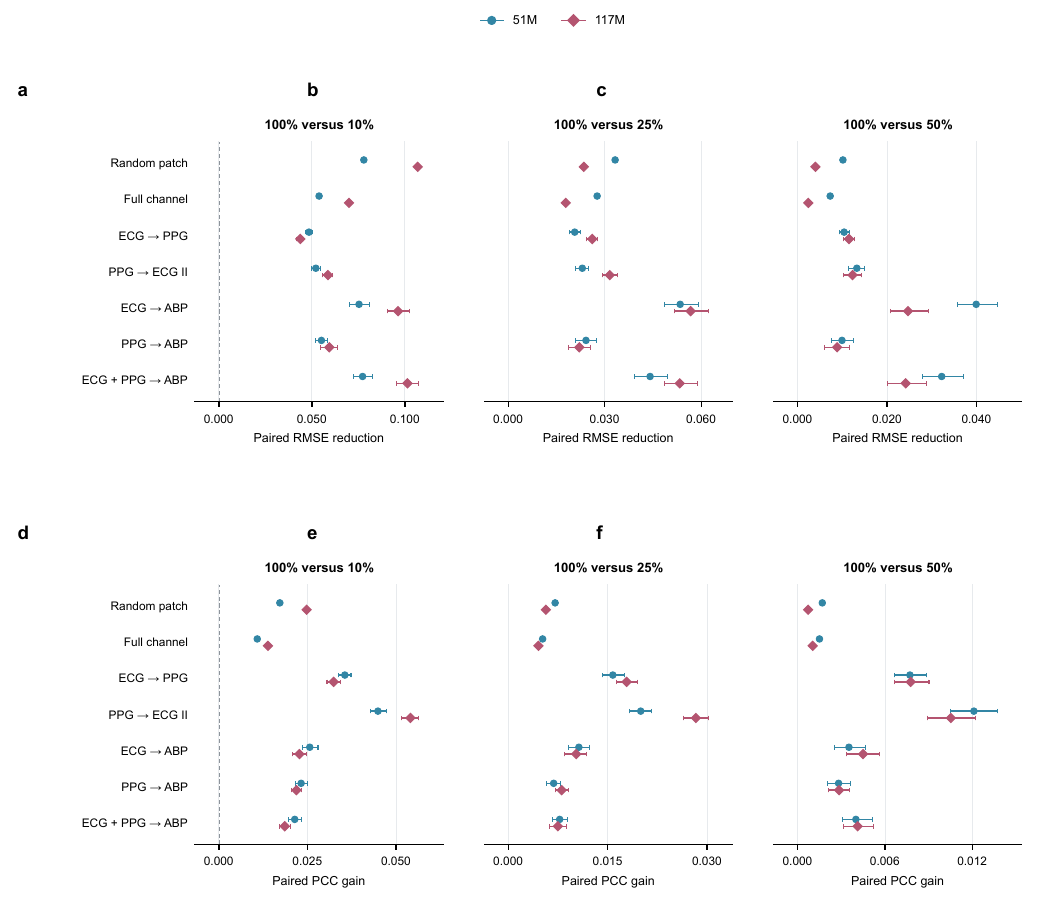}
\caption{\textbf{Paired effects of using the full pretraining corpus.} \textbf{a--c}, RMSE reduction and \textbf{d--f}, PCC gain for the 100\% checkpoint relative to the 10\%, 25\% and 50\% checkpoints, respectively. Each panel includes seven tasks and both model scales. Effects are equal-group averages of paired per-group differences. Positive values favour the 100\% checkpoint; RMSE reduction is computed as subset minus 100\% in normalized amplitude units, and PCC gain as 100\% minus subset. Horizontal bars show 95\% confidence intervals from 2,000 paired group bootstrap draws. Filled symbols denote $P_{\mathrm{Holm}}<0.05$ from two-sided paired group t tests corrected over the original family of 84 comparisons. Supplementary Note~\ref{note:statistics} defines the statistical procedures.}
\label{fig:s-r6-paired}
\end{figure*}
\begin{figure*}[p]
\centering
\includegraphics[width=\textwidth,height=0.68\textheight,keepaspectratio]{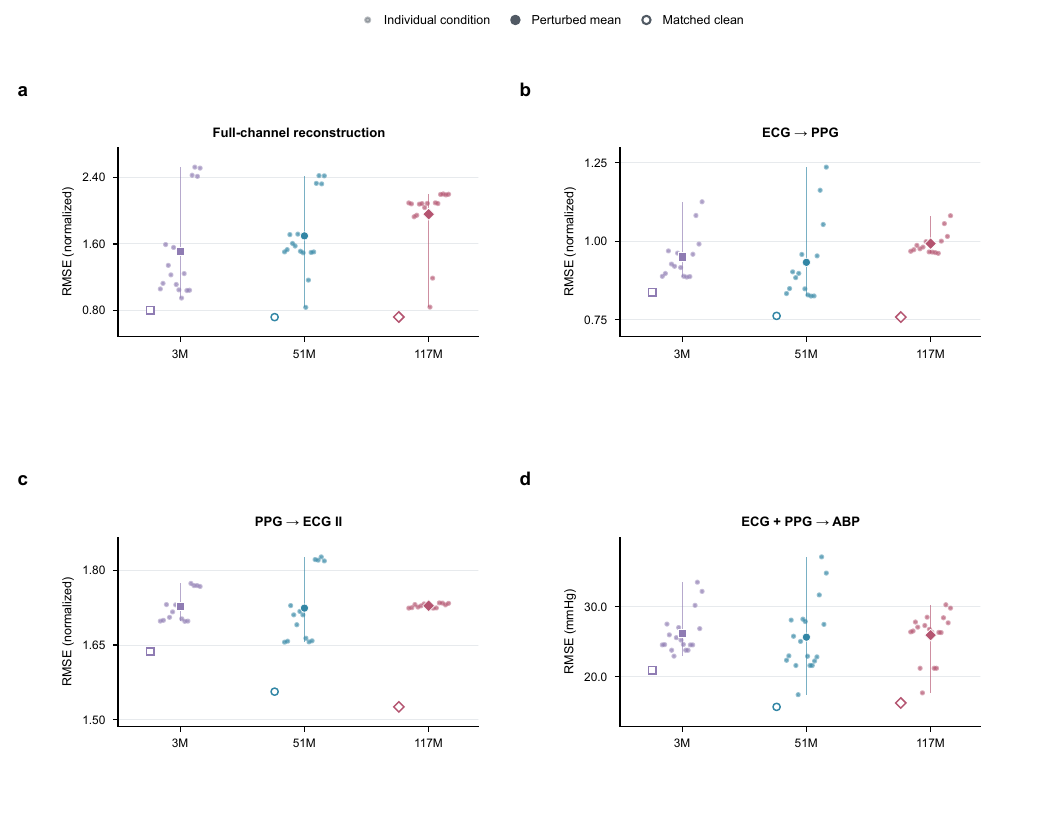}
\caption{\textbf{Task-specific responses to all evaluated signal perturbations.} RMSE for \textbf{a}, full-channel reconstruction; \textbf{b}, ECG-to-PPG synthesis; \textbf{c}, PPG-to-ECG-II synthesis; and \textbf{d}, joint ECG--PPG-to-ABP prediction. Small points show every non-clean condition; large filled symbols show equal-condition means, hollow symbols show matched-clean performance, and vertical lines span the minimum and maximum condition values. Each scale includes 16, 14, 14 and 18 perturbations in \textbf{a--d}, respectively. The figure contains 186 perturbation estimates and 12 matched-clean estimates. Panels \textbf{a--c} use normalized amplitude units and \textbf{d} uses mmHg. Condition definitions and summary metrics are provided in Supplementary Table~\ref{tab:s12}.}
\label{fig:s-r6-perturbations}
\end{figure*}
\clearpage

\end{document}